\expandafter\def\csname ver@epstopdf-base.sty\endcsname{2020/01/24}
\documentclass[11pt]{amsart}
\usepackage[margin=1.15in]{geometry}
\usepackage{amsmath,amssymb,amsthm,mathtools}
\usepackage[T1]{fontenc}
\usepackage{lmodern}
\usepackage{microtype}
\SetExpansion[context=sloppy]{encoding=*}{}
\usepackage{enumitem}
\usepackage{xcolor}
\usepackage[colorlinks=true,linkcolor=blue!50!black,citecolor=green!35!black,urlcolor=blue!50!black]{hyperref}
\usepackage{aliascnt}
\usepackage[capitalise,nameinlink]{cleveref}
\usepackage{etoolbox}

\theoremstyle{plain}
\newtheorem{theorem}{Theorem}[section]
\newaliascnt{proposition}{theorem}
\newtheorem{proposition}[proposition]{Proposition}
\aliascntresetthe{proposition}
\crefname{proposition}{Proposition}{Propositions}
\newaliascnt{lemma}{theorem}
\newtheorem{lemma}[lemma]{Lemma}
\aliascntresetthe{lemma}
\crefname{lemma}{Lemma}{Lemmas}
\theoremstyle{definition}
\newaliascnt{definition}{theorem}
\newtheorem{definition}[definition]{Definition}
\aliascntresetthe{definition}
\crefname{definition}{Definition}{Definitions}
\newaliascnt{example}{theorem}
\newtheorem{example}[example]{Example}
\aliascntresetthe{example}
\crefname{example}{Example}{Examples}
\newtheorem{assumption}{Assumption}

\theoremstyle{remark}
\newaliascnt{remark}{theorem}
\newtheorem{remark}[remark]{Remark}
\aliascntresetthe{remark}
\crefname{remark}{Remark}{Remarks}
\numberwithin{equation}{section}

\crefname{assumption}{Assumption}{Assumptions}
\crefname{example}{Example}{Examples}

\newcommand{\Td}{\mathbb{T}^d}
\newcommand{\R}{\mathbb{R}}
\newcommand{\Z}{\mathbb{Z}}

\newcommand{\PT}{\mathcal{P}(\mathbb{T}^d)}
\newcommand{\Ex}{\mathbb{E}}
\newcommand{\Pb}{\mathbb{P}}
\newcommand{\dd}{\,\mathrm{d}}
\newcommand{\ds}{\mathrm{d}}
\newcommand{\eps}{\varepsilon}
\newcommand{\OT}{\mathrm{OT}_\varepsilon}
\newcommand{\Sk}{S_\varepsilon}
\newcommand{\KL}{\mathrm{KL}}
\newcommand{\Hs}{\mathcal{H}_\varepsilon}
\newcommand{\Hsd}{\mathcal{H}_\varepsilon^{*}}
\newcommand{\Adm}{\mathrm{Adm}}
\newcommand{\Kin}{\mathcal{K}}
\newcommand{\Ecal}{\mathcal{E}}
\newcommand{\Kop}{\mathbf{K}}
\newcommand{\Lc}{L_c}
\newcommand{\Dc}{D_c}
\newcommand{\Lip}{\operatorname{Lip}}
\newcommand{\osc}{\operatorname{osc}}
\newcommand{\Law}{\operatorname{Law}}
\newcommand{\dvg}{\operatorname{div}}
\newcommand{\hnu}[1][\nu]{h^{#1}_{\varepsilon}}
\newcommand{\Breg}[2]{\mathrm{D}^{\nu}_{\varepsilon}(#1\,|\,#2)}
\newcommand{\Wone}{W_1}
\newcommand{\Wtwo}{W_2}
\newcommand{\mst}{m_{*}}
\newcommand{\Qw}{Q_W}
\newcommand{\A}[1]{\textup{\ref{ass:#1}}}
\newcommand{\app}[1]{Appendix~\ref{#1}}
\newcommand{\Gmap}{\mathcal{G}}
\newcommand{\Lgen}{\ell_{\mathcal{G}}}
\newcommand{\Mgen}{M_{\mathcal{G}}}
\newcommand{\Jemp}{J_{C,N}}

\title[Mean-field control for generative modeling]
{Mean-Field Control for Generative Modeling:
Sinkhorn Penalization and Convergence Analysis}

\author[Marwane Boutayeb]{Marwane Boutayeb$^{*}$}
\author{Badr Missaoui}
\thanks{Mohammed VI Polytechnic University, Rabat, Morocco.}
\thanks{\emph{E-mail addresses}: \texttt{marwane.boutayeb@um6p.ma}, \texttt{badr.missaoui@um6p.ma}.}
\thanks{$^{*}$Corresponding author: Marwane Boutayeb.}

\begin{document}

\begin{abstract}
In this paper, we introduce a generative framework based on stochastic dynamics that transports an initial probability distribution toward a prescribed target distribution. The problem is formulated as a mean-field control problem where the terminal distribution is enforced to match the target through Sinkhorn divergence penalty. In addition to the kinetic energy of the control, the running cost contains a nonlocal interaction energy of the marginal laws. The optimality conditions are characterized by a coupled Hamilton–Jacobi–Bellman and Fokker–Planck system whose terminal
condition involves the first variation of the Sinkhorn divergence. We establish the existence and uniqueness of solution for every penalization parameter, and show that, as the penalization parameter tends to infinity, the penalized soft constrained functionals $\Gamma$-converge to the hard constrained problem. We also establish the convergence of the terminal laws when the target distribution is approximated by empirical measures. Finally, We prove that optimal controls of the soft terminal problem converge in $L^2$ toward those of the hard constrained problem and provide a quantitative convergence rate.



\end{abstract}

\maketitle

\section{Introduction}\label{sec:intro}

The aim of generative modeling is to provide a framework in which we can produce new data samples from a probability distribution that is known only through observations. A common approach is to start from a reference probability distribution which is easy to sample from (typically a Gaussian) and then learn a transformation that transports this distribution into the target distribution. In a continuous-time setting, such a transformation can be described by a stochastic process whose initial law is prescribed and whose terminal law is expected to match the target. This point of view makes the problem of learning a generative model closely related to mathematical fields such as stochastic control theory and optimal transport.

Stochastic differential equations have become an important tool in this setting, especially through diffusion-based generative models. One interesting example is that of score-based diffusion models, where we transform a data distribution into a simple reference distribution by adding noise gradually. A score-matching objective is then used to estimate the score function, which allows us to generate new samples from the target by simulating the reverse-time dynamics~\cite{song2021score}. Another important example to consider is the Schr\"odinger bridge problem. It consists of finding a probability measure on the space of trajectories whose initial and terminal marginals are prescribed, while minimizing the relative entropy with respect to the law of the reference process. When the latter is a Brownian motion, the problem admits an equivalent stochastic optimal control formulation, where the drift of the reference diffusion is modified to satisfy the prescribed marginal constraints while minimizing a quadratic control cost~\cite{Leonard2014,DaiPra1991}. This formulation has also motivated the development of generative models based on Schr\"odinger bridges~\cite{DeBortoli2021}.

However, the classical Schr\"odinger bridge problem imposes hard constraints on the initial and terminal distributions, which can make the problem difficult to solve numerically, particularly in high-dimensional settings and when the target distribution is known only through empirical observations. To overcome these difficulties, several works have considered a relaxed formulation of the original problem by introducing a terminal penalty that measures the discrepancy between the terminal distribution of the controlled process and the prescribed target distribution. In particular, \cite{GargZhangZhou2024} studied a soft-constrained formulation using the Kullback--Leibler divergence as a terminal penalty, while \cite{MaTanXu2025} considered more general terminal penalties and established convergence results as the penalty parameter tends to infinity.

Another interesting aspect to take into consideration is that one may wish to account for interactions between particles during their evolution. This can be achieved through a mean-field control formulation, where the running cost depends not only on the state and the control, but also on the probability distribution of the population. In this setting, the optimal control takes into account the evolution of the entire population, allowing interactions to influence the transport process throughout the time interval, which provides a more general framework for generative modeling where both the evolution of the distribution and its terminal matching can be considered.

In this paper, we introduce a mean-field control problem for a generative modeling framework, where the objective is to learn a stochastic process that transports a prescribed initial probability distribution toward a given target distribution. More precisely, on the flat torus $\Td$, we consider the controlled stochastic differential equation
\begin{equation}\label{eq:SDE}
\ds X_t=u(t,X_t)\dd t+\sigma\dd B_t,\qquad X_0\sim\rho_0,
\end{equation}
where $u$ denotes the control, $\sigma>0$ is the diffusion coefficient, $a=\sigma^2/2$, $(B_t)_{t\in[0,T]}$ is a standard $d$-dimensional Brownian motion, and $\rho_t=\Law(X_t)$. Given a target distribution $\nu$, we minimize
\begin{equation}\label{eq:JC-intro}
J_C(\rho,u)=\frac12\int_0^T\!\!\int_{\Td}|u(t,x)|^2\dd\rho_t(x)\dd t+\int_0^TF(\rho_t)\dd t+C\,\Sk(\rho_T,\nu),
\end{equation}
where $C>0$ is the penalty parameter, the interaction energy is
\begin{equation}\label{eq:F}
F(\mu)=\frac12\iint_{\Td\times\Td}W(x-y)\dd\mu(x)\dd\mu(y),
\end{equation}
and $\Sk$ is the Sinkhorn divergence with entropic parameter $\eps>0$ and cost $c$:
\begin{equation}\label{eq:OT-Sk}
\begin{aligned}
\OT(\mu,\eta)&=\inf_{\pi\in\Pi(\mu,\eta)}\Big\{\int c\dd\pi+\eps\,\KL(\pi\,|\,\mu\otimes\eta)\Big\},\\
\Sk(\mu,\eta)&=\OT(\mu,\eta)-\tfrac12\OT(\mu,\mu)-\tfrac12\OT(\eta,\eta).
\end{aligned}
\end{equation}
Here $\Pi(\mu,\eta)$ is the set of couplings of $\mu$ and $\eta$. The entropic parameter $\eps$ is fixed throughout, and constants may depend on it; no estimate below is asserted uniformly as $\eps\downarrow0$. The optimality conditions (derived formally in \cref{sec:formal}) form the Hamilton--Jacobi--Bellman (HJB) and Fokker--Planck (FP) system
\begin{equation}\label{eq:system}
\left\{
\begin{aligned}
&-\partial_t\phi-a\Delta\phi+\tfrac12|\nabla\phi|^2=W*\rho_t &&\text{in }(0,T)\times\Td,\\
&\partial_t\rho-a\Delta\rho-\dvg(\rho\nabla\phi)=0 &&\text{in }(0,T)\times\Td,\\
&\rho(0)=\rho_0,\qquad\phi(T)=C\,\hnu(\rho_T), &&
\end{aligned}
\right.
\qquad u=-\nabla\phi,
\end{equation}
where $\hnu(\mu)=f_{\mu,\nu}-p_\mu-\int(f_{\mu,\nu}-p_\mu)\dd x$ is the first variation of $\mu\mapsto\Sk(\mu,\nu)$: the Schr\"odinger potential of $(\mu,\nu)$ minus the self-potential of $\mu$ (\cref{sec:potentials}), normalized to have zero mean.

\subsection{Contributions}\label{sec:main-results}

The standing assumption \A{R} is stated in \cref{sec:notation}; the positive definiteness condition \A{K} on the Gibbs kernel $e^{-c/\eps}$ and the convexity condition \A{CV} on the interaction are in \cref{sec:setting}.

\begin{itemize}[leftmargin=*]
\item \textbf{Finite penalty.} Under \A{R}, for every $C>0$ and every target $\nu\in\PT$, atomic targets included, \eqref{eq:system} has a solution, obtained by the Hopf--Cole transform and a Schauder fixed point on H\"older law curves (\cref{thm:existence}). The value function lies in $C^{1+\gamma/2,2+\gamma}$, the law solves the FP equation weakly and has a classical, strictly positive density at positive times; at $t=0$ it is the H\"older density $\rho_0$, which may vanish. The key input is that $C\hnu(\mu)$ is bounded in $C^3$ uniformly in $\mu$ and $\nu$ and depends continuously on $\mu$ (\cref{lem:terminal-derivative}). Under \A{R}, $J_C$ also attains its minimum (\cref{lem:existence-any}). Under \A{K} and \A{CV}, every admissible pair satisfies the exact identity
\begin{equation}\label{eq:verification-intro}
J_C(\rho,u)-J_C(\rho_C,u_C)=\frac12\int_0^T\!\!\int|u-u_C|^2\dd\rho_t\dd t+\frac12\int_0^T\Qw(\rho_t-\rho_{C,t})\dd t+C\,\Breg{\rho_T}{\rho_C(T)},
\end{equation}
with $u_C=-\nabla\phi_C$, the interaction quadratic form $\Qw\ge0$ and the Bregman remainder $\Breg{\cdot}{\cdot}\ge0$ of $\Sk(\cdot,\nu)$; hence the solution is the unique minimizer (\cref{thm:verification}). The error is weighted by the competitor's law.
\item \textbf{Penalization limit.} Under \A{K}, $J_C$ $\Gamma$-converges in a law--flux topology to the hard-constrained (planning) functional and $V_C=\inf J_C$ increases to $V_\infty\in\R\cup\{+\infty\}$. If $\nu$ is reachable with finite energy (\A{F}), cluster points of minimizers solve the planning problem and $C\,\Sk(\rho_C(T),\nu)\to0$; under \A{CV} as well, $u_C\to u^*$ in $L^2(\rho^*_t\dd t)$ (\cref{thm:gamma,thm:strong}). Every admissible pair satisfies $\KL(\rho_T\,|\,e^{aT\Delta}\rho_0)\le\frac1{2\sigma^2}\int_0^T\!\int|u|^2\dd\rho_t\dd t$ (\cref{prop:entropy}), so empirical targets are not reachable and $V_C\to\infty$ for them.
\item \textbf{Empirical targets.} For an arbitrary population law $\nu$, every deterministic $C_N\to\infty$ and $\delta_N=o(C_N)$, the terminal laws of $\delta_N$-minimizers of the problems with empirical targets $\nu_N$ converge to $\nu$ in $\Wtwo$ almost surely, with no relation between $C_N$ and $N$ (\cref{thm:empirical}). The proof compares with reachable smooth approximations of $\nu$.
\item \textbf{Conditional rates.} Assume \A{K}, \A{CV}, that the planning system has a classical solution with terminal multiplier $\lambda$ (\A{M}), and the source condition $\lambda e^{-p_\nu/\eps}\in\Hs$, the reproducing kernel Hilbert space of the Gibbs kernel (\A{SRC}). Then, with an explicit $A$ independent of $C$ (\cref{thm:rates}),
\begin{equation}\label{eq:rates-intro}
\int_0^T\!\!\int|u_C-u^*|^2\dd(\rho_{C,t}+\rho^*_t)\dd t\le\frac A{2C},\qquad\Sk(\rho_C(T),\nu)\le\frac A{C^2},\qquad0\le V_\infty-V_C\le\frac A{4C}.
\end{equation}
The weighted $L^2$ norm of the feedback error is thus $O(C^{-1/2})$.
\end{itemize}

\smallskip\noindent\emph{What is recalled and what is new.} The facts on Schr\"odinger potentials and Sinkhorn divergences in \cref{sec:potentials} are known: duality, first variation, convexity, continuity of potentials and the transformed-kernel lower bound~\cite{FeydyEtAl2019,SejourneEtAl2023}; the sup-norm stability of the terminal derivative adapts~\cite{DeligiannidisDeBortoliDoucet2024}. The penalization principle behind \cref{thm:gamma} and the source-condition mechanism behind \cref{thm:rates} are standard~\cite{DalMaso1993,BurgerOsher2004}. What we add is their combination for this nonlocal, diffusive system with a Sinkhorn penalty: existence for arbitrary targets, the exact identity~\eqref{eq:verification-intro} with the Sinkhorn Bregman remainder, endpoint consistency for empirical targets, and a quantitative comparison carried out in the transformed variables of the Sinkhorn divergence. We did not locate these statements in the literature we checked; this is not a claim of priority.

\smallskip\noindent\emph{Mechanism of the rates.} The basic identity of \cref{prop:basic-identity}, applied to the planning solution, expresses the excess running cost of any admissible pair through $\int\lambda\dd(\rho_T-\nu)$. Adding it to~\eqref{eq:verification-intro} with the planning solution as competitor cancels the value gaps, and the error weighted by $\rho_C+\rho^*$ is bounded by this pairing minus $C$ times the terminal divergence (\cref{prop:comparison}). Two inequalities close the estimate: the lower bound $\Sk(\mu,\eta)\ge\frac\eps2\|\beta_\mu-\beta_\eta\|^2_{\Hsd}$, $\beta_\mu=e^{p_\mu/\eps}\mu$, of~\cite[Proposition~16]{SejourneEtAl2023}, and, under \A{SRC}, a bound of the pairing by $\|\beta_{\rho_C(T)}-\beta_\nu\|_{\Hsd}$ (\cref{lem:pairing}). This is the scheme of~\cite{BurgerOsher2004}, with the nonlinear map $\mu\mapsto\beta_\mu$ in place of a linear forward operator.

\subsection{Related work}\label{sec:literature}

\emph{Sinkhorn divergences.} Entropic optimal transport goes back to the Schr\"odinger problem~\cite{Leonard2014}; for its computation by Sinkhorn scaling, see~\cite{PeyreCuturi2019}. Sinkhorn divergences were proposed as losses in~\cite{GenevayPeyreCuturi2018}; their potentials, gradients, convexity and metric properties are in~\cite{FeydyEtAl2019}, the unbalanced theory and the transformed-kernel lower bound in~\cite{SejourneEtAl2023}. Stability of potentials with respect to the marginals is studied qualitatively in~\cite{FeydyEtAl2019,NutzWiesel2023}, and quantitatively in~\cite{DeligiannidisDeBortoliDoucet2024,CarlierChizatLaborde2024}; the projective-metric contraction goes back to~\cite{Birkhoff1957,Bushell1973}, see~\cite{PeyreCuturi2019} for Sinkhorn's algorithm.

\emph{Soft terminal constraints.} Soft-constrained Schr\"odinger bridges were introduced with a Kullback--Leibler penalty in~\cite{GargZhangZhou2024} and analyzed with general penalties in~\cite{MaTanXu2025}. A maximum mean discrepancy penalty is used in~\cite{Nakano2026JJIAM}, where~\cite[Theorem~3.1]{Nakano2026JJIAM} gives convergence of the penalized values and vanishing of the weighted penalty. Penalization is also the route of~\cite{HernandezTangpi2025} for mean-field Schr\"odinger problems; see also~\cite{BackhoffConfortiGentilLeonard2020}. A kernel terminal penalty with a running interaction appears in the potential mean-field games of~\cite{Nakano2026MFG}. For mean-field optimal transport, \cite[Section~3.1]{BaudeletEtAl2024} replaces the planning constraint by a terminal Wasserstein penalty computed with entropic regularization; that work is numerical and its penalty is not a debiased Sinkhorn divergence at fixed $\eps$. In first-order planning with local couplings, \cite[Section~3 of the preprint version arXiv:1811.02706v2]{GraberMeszarosSilvaTonon2019} obtains planning solutions as $\Gamma$-limits of games with penalized final couplings; \cref{thm:gamma} is an instance of the same principle in a different setting.

\emph{Planning problems and source conditions.} Mean-field games go back to~\cite{LasryLions2007}. For the planning problem, \cite{Porretta2014} proves existence of weak solutions for nondegenerate second-order systems with local couplings, and~\cite{GraberMeszarosSilvaTonon2019,OrrieriPorrettaSavare2019} develop variational approaches to first-order problems. These works do not give the classical solvability required in \A{M} for our nonlocal diffusive system. In variational regularization, a source condition on the multiplier yields $O(\lambda^{-1})$ Bregman estimates by completing a square~\cite[Theorem~1]{BurgerOsher2004}; \cref{thm:rates} follows this scheme.

\emph{Comparison with~\cite{MaTanXu2025}.} Both works replace a hard terminal constraint by $C$ (there $k$) times a penalty and let $C\to\infty$. \cite{MaTanXu2025} works on $\R^d$ with a reference drift, no interaction, a general penalty with a coercivity condition and a condition bounding the pointwise density gap by the penalty, and a target with a density; its existence argument is a fixed point on terminal laws through a static entropic problem, and its rates use the Doob $h$-transform and the Bismut--Elworthy--Li formula. Here the state space is $\Td$, the running cost contains $F$, the penalty $\Sk$ is continuous on $\PT$ and does not control pointwise density gaps, and the methods are a fixed point on law curves and verification identities. For a Dirac initial law, \cite[Theorem~4.1]{MaTanXu2025} bounds $\int_0^T|\hat\alpha^k(t,x)-\hat\alpha(t,x)|\dd t$ by a multiple of $k^{-1}$ for every $x$, and~\cite[Theorem~6.4]{MaTanXu2025} gives such bounds uniformly on balls for general initial laws; its value and terminal-law estimates~\cite[Propositions~4.4 and~4.5]{MaTanXu2025} hold at an early-stopping time $T-\delta$. Our bound~\eqref{eq:rates-intro} concerns the squared error integrated against $\rho_{C,t}+\rho^*_t$, with value and divergence bounds at $T$, under \A{M} and \A{SRC} instead of density bounds. Neither type of estimate implies the other.

A companion paper~\cite{CompanionB} analyzes a neural approximation of~\eqref{eq:system} with an empirical target; the present paper does not rely on it.

\subsection{Organization}\label{sec:organization}

\Cref{sec:setting} collects the assumptions and preliminaries, \cref{sec:finite} treats a fixed penalty, \cref{sec:limit} the limit $C\to\infty$ and empirical targets, and \cref{sec:rates} the rates; \cref{sec:conclusion} concludes. The appendices contain the proofs on potentials (\app{app:potentials}), the PDE construction (\app{app:pde}), and compactness and the entropy bound (\app{app:fluxes}).

\section{Model, assumptions and preliminaries}\label{sec:setting}

\subsection{Notation and standing assumption}\label{sec:notation}

We identify $\Td$ with $[0,1)^d$, with the normalized Lebesgue measure $\dd x$ and the geodesic distance $d(x,y)=\min_{k\in\Z^d}|x-y+k|$; the diameter is $D=\sqrt d/2$. Lipschitz constants refer to $d$, and $\Lip(f)=\|\nabla f\|_\infty$ for $f\in C^1(\Td)$. The set $\PT$ of Borel probability measures carries the narrow topology, which on the compact space $\Td$ is the topology of $W_p$ for every $p\in[1,\infty)$; moreover $\Wone\le\Wtwo\le D$. We use the Kantorovich--Rubinstein formula $\Wone(\mu,\eta)=\sup\{\int f\dd(\mu-\eta):\Lip(f)\le1\}$ and write $\osc(f)=\sup f-\inf f$, so that $\osc(f)\le2\|f\|_\infty$. The parabolic spaces $C^{1,2}$ and $C^{1+\gamma/2,2+\gamma}$ on $[0,T]\times\Td$ consist of functions with one time and two space derivatives that are continuous, respectively $\gamma$-H\"older continuous for the parabolic distance $d(x,y)+|t-s|^{1/2}$~\cite{Krylov1996}. Constants may depend on $d$, $T$, $\sigma$, $\eps$ and on the bounds in the assumptions; dependence on $C$ is always indicated.

\begin{assumption}\label{ass:R}
The horizon $T$, the diffusion coefficient $\sigma$ and the entropic parameter $\eps$ are positive, and $a=\sigma^2/2$. The interaction potential $W\in C^2(\Td)$ is real valued and even. The cost $c\in C^4(\Td\times\Td)$ is real valued, symmetric and nonnegative, with $c(x,x)=0$. The initial law $\rho_0$ has a nonnegative density of unit mass in $C^{\gamma_0}(\Td)$ for some $\gamma_0\in(0,1)$. The target $\nu\in\PT$ is arbitrary unless further conditions are imposed.
\end{assumption}

\subsection{Interaction energy}\label{sec:interaction}

Since $W$ is bounded, $|F|\le\frac12\|W\|_\infty$ on $\PT$. For a finite signed measure $\vartheta$ with $\vartheta(\Td)=0$ put $\Qw(\vartheta)=\iint W(x-y)\dd\vartheta(x)\dd\vartheta(y)$, and write $W*\rho(x)=\int W(x-y)\dd\rho(y)$. Expanding the bilinear form $F(\rho+\vartheta)$ with $\vartheta=\mu-\rho$, the two cross terms are equal because $W$ is even, so
\begin{equation}\label{eq:F-expansion}
F(\mu)-F(\rho)=\int(W*\rho)\dd(\mu-\rho)+\tfrac12\Qw(\mu-\rho),\qquad\mu,\rho\in\PT .
\end{equation}
For each $x$ the map $y\mapsto W(x-y)$ is $\|\nabla W\|_\infty$-Lipschitz, so the Kantorovich--Rubinstein formula gives
\begin{equation}\label{eq:conv-Lip}
\|W*\mu-W*\rho\|_\infty\le\|\nabla W\|_\infty\Wone(\mu,\rho).
\end{equation}
Subtracting from~\eqref{eq:F-expansion} the same identity with $\mu$ and $\rho$ exchanged gives $2(F(\mu)-F(\rho))=\int(W*\mu+W*\rho)\dd(\mu-\rho)$, whose integrand is $2\|\nabla W\|_\infty$-Lipschitz. Hence, for $\mu,\rho\in\PT$ and law curves $\rho_n,\rho\in C([0,T];\PT)$,
\begin{equation}\label{eq:F-Lip}
\begin{gathered}
|F(\mu)-F(\rho)|\le\|\nabla W\|_\infty\Wone(\mu,\rho),\\
\Big|\int_0^TF(\rho_{n,t})\dd t-\int_0^TF(\rho_t)\dd t\Big|\le T\|\nabla W\|_\infty\sup_{t\in[0,T]}\Wone(\rho_{n,t},\rho_t).
\end{gathered}
\end{equation}
In particular the interaction action is continuous for uniform $\Wone$ convergence of law curves.

We write $\widehat W(n)=\int W(x)e^{-2\pi in\cdot x}\dd x$ and $\hat\vartheta(n)=\int e^{-2\pi in\cdot x}\dd\vartheta(x)$ for $n\in\Z^d$. Since $W$ is real and even, $\widehat W(n)=\widehat W(-n)\in\R$.

\begin{assumption}\label{ass:CV}
$\widehat W(n)\ge0$ for every $n\in\Z^d\setminus\{0\}$.
\end{assumption}

\begin{lemma}\label{lem:CV}
Let $W\in C(\Td)$ be real valued and even. The following are equivalent: \textup{(i)} \A{CV}; \textup{(ii)} $\Qw(\vartheta)\ge0$ for every finite signed measure $\vartheta$ with $\vartheta(\Td)=0$; \textup{(iii)} $F$ is convex on $\PT$. Under \A{CV}, $\sum_{n\ne0}\widehat W(n)<\infty$, the Fourier series of $W$ converges absolutely and uniformly to $W$, and
\begin{equation}\label{eq:QW-Fourier}
\Qw(\vartheta)=\sum_{n\in\Z^d\setminus\{0\}}\widehat W(n)\,|\hat\vartheta(n)|^2\qquad\text{whenever }\vartheta(\Td)=0 .
\end{equation}
\end{lemma}

\begin{proof}
Write $e_n(x)=e^{2\pi in\cdot x}$, and let $\mathcal F_M(x)=\prod_{\ell=1}^dF_M(x_\ell)$, where $F_M(\theta)=\frac1M\big(\frac{\sin(\pi M\theta)}{\sin(\pi\theta)}\big)^2$ is the Fej\'er kernel, with coefficients $w_M(n)=\prod_\ell(1-|n_\ell|/M)_+$. Since $\mathcal F_M\ge0$ is an approximate identity, $\mathcal F_M*h=\sum_nw_M(n)\hat h(n)e_n\to h$ uniformly for every $h\in C(\Td)$. Two consequences are used here and in \cref{sec:gibbs}.
\begin{enumerate}[label=\textup{(F\arabic*)},leftmargin=*]
\item\label{F1} If $h\in C(\Td)$ and $\hat h(n)\ge0$ for all $n$, then $\sum_n\hat h(n)=\lim_M\sum_nw_M(n)\hat h(n)=\lim_M(\mathcal F_M*h)(0)=h(0)$, by monotone convergence, since $w_M(n)\uparrow1$.
\item\label{F2} If $h\in C(\Td)$ and $\sum_n|\hat h(n)|<\infty$, then $S=\sum_n\hat h(n)e_n$ is continuous with $\hat S=\hat h$, so $S-h=\lim_M\mathcal F_M*(S-h)=0$: the Fourier series converges uniformly to $h$.
\end{enumerate}

\emph{\textup{(i)}$\Rightarrow$\textup{(ii)}.} By~\ref{F1} applied to $W-\widehat W(0)$, $\sum_{n\ne0}\widehat W(n)=W(0)-\widehat W(0)<\infty$, and by~\ref{F2}, $W=\sum_n\widehat W(n)e_n$ uniformly. Since $\int e_n\dd\vartheta=\overline{\hat\vartheta(n)}$ and $\hat\vartheta(0)=\vartheta(\Td)=0$, termwise integration against $\vartheta\otimes\vartheta$ gives
\[
\Qw(\vartheta)=\sum_n\widehat W(n)\int e_n(x)\dd\vartheta(x)\int\overline{e_n(y)}\dd\vartheta(y)=\sum_{n\ne0}\widehat W(n)\,|\hat\vartheta(n)|^2\ge0 .
\]

\emph{\textup{(ii)}$\Rightarrow$\textup{(iii)}.} Let $\mu,\rho\in\PT$, $\vartheta=\mu-\rho$ and $\theta\in[0,1]$. By~\eqref{eq:F-expansion} with base point $\rho$, applied to $\rho+\theta\vartheta$ and to $\mu$,
\begin{equation}\label{eq:convexity-gap}
\begin{aligned}
\theta F(\mu)+(1-\theta)F(\rho)-F(\theta\mu+(1-\theta)\rho)&=\theta\cdot\tfrac12\Qw(\vartheta)-\tfrac{\theta^2}2\Qw(\vartheta)\\
&=\frac{\theta(1-\theta)}{2}\,\Qw(\mu-\rho)\ge0 ,
\end{aligned}
\end{equation}
the terms that are linear in $\vartheta$ having cancelled.

\emph{\textup{(iii)}$\Rightarrow$\textup{(i)}.} Fix $n\ne0$, and let $\mu=(1+\cos(2\pi n\cdot x))\dd x$ and $\rho=\dd x$. By~\eqref{eq:convexity-gap} with $\theta=\frac12$, convexity gives $\Qw(\vartheta)\ge0$ for $\vartheta=\cos(2\pi n\cdot x)\dd x$. With $\cos\alpha\cos\beta=\frac12[\cos(\alpha-\beta)+\cos(\alpha+\beta)]$ and the substitution $x=y+z$,
\[
\Qw(\vartheta)=\frac12\int W(z)\cos(2\pi n\cdot z)\dd z+\frac12\int W(z)\int\cos\big(2\pi n\cdot(2y+z)\big)\dd y\dd z=\frac12\widehat W(n),
\]
because the inner integral vanishes for $2n\ne0$ and $W$ is even. Hence $\widehat W(n)\ge0$.
\end{proof}

Convexity is not strict in general: for $d=1$ and $W(x)=\theta\cos(2\pi jx)$ with $\theta>0$ and $j\ge1$, \eqref{eq:QW-Fourier} gives $\Qw(\vartheta)=\theta|\hat\vartheta(j)|^2$, which vanishes whenever $\hat\vartheta(j)=0$.

\begin{example}\label{ex:heat}
Let $\Theta_s$, $s>0$, be the periodic heat kernel, the kernel of $e^{s\Delta}$, so that $\widehat\Theta_s(n)=e^{-4\pi^2s|n|^2}$. Then $W=\Theta_s$ is smooth, even and satisfies \A{CV}. Integrating its absolutely convergent Fourier series against $\mu\otimes\mu$ and using Parseval's identity gives $F(\mu)=\frac12\sum_ne^{-4\pi^2s|n|^2}|\hat\mu(n)|^2=\frac12\|\Theta_{s/2}*\mu\|^2_{L^2(\Td)}$.
\end{example}

\subsection{The Gibbs kernel}\label{sec:gibbs}

Let
\begin{equation}\label{eq:gibbs}
k(x,y)=\exp\Big(-\frac{c(x,y)}{\eps}\Big),\qquad(\Kop\vartheta)(x)=\int_{\Td}k(x,y)\dd\vartheta(y).
\end{equation}
Under \A{R}, $e^{-\|c\|_\infty/\eps}\le k\le k(x,x)=1$.

\begin{assumption}\label{ass:K}
The kernel $k$ is positive semidefinite, and its reproducing kernel Hilbert space $\Hs$ is dense in $C(\Td)$ for the uniform norm.
\end{assumption}

When $k$ is positive semidefinite we put, for finite signed measures,
\begin{equation}\label{eq:dual-norm}
\langle\vartheta_1,\vartheta_2\rangle_{\Hsd}=\iint k\dd\vartheta_1\dd\vartheta_2,\qquad\|\vartheta\|^2_{\Hsd}=\langle\vartheta,\vartheta\rangle_{\Hsd}=\|\Kop\vartheta\|^2_{\Hs}.
\end{equation}
Indeed, $y\mapsto k_y=k(\cdot,y)$ is continuous into $\Hs$, because $\|k_y-k_{y'}\|^2_{\Hs}=k(y,y)-2k(y,y')+k(y',y')$. Hence the Bochner integral $\int k_y\dd\vartheta(y)$ exists in $\Hs$; evaluating it at $x$ shows that it equals $\Kop\vartheta$. The reproducing property $f(y)=\langle f,k_y\rangle_{\Hs}$ then gives $\langle f,\Kop\vartheta\rangle_{\Hs}=\int f\dd\vartheta$ for $f\in\Hs$, which yields the last identity in~\eqref{eq:dual-norm} and
\begin{equation}\label{eq:H-pairing}
\Big|\int f\dd\vartheta\Big|\le\|f\|_{\Hs}\,\|\vartheta\|_{\Hsd},\qquad f\in\Hs .
\end{equation}
Under \A{K}, $\|\cdot\|_{\Hsd}$ is a norm: if $\|\vartheta\|_{\Hsd}=0$, then $\int f\dd\vartheta=0$ for $f$ in the dense set $\Hs$, hence for all $f\in C(\Td)$, and $\vartheta=0$.

For translation-invariant kernels, \A{K} and the space $\Hs$ are read off from the Fourier coefficients.

\begin{lemma}\label{lem:TI-RKHS}
Let $\kappa\in C(\Td)$ be real and even with $\kappa(0)=1$ and $\hat\kappa(n)>0$ for all $n\in\Z^d$, and let $k(x,y)=\kappa(x-y)$. Then $\sum_n\hat\kappa(n)=1$, the kernel $k$ is positive semidefinite, and
\begin{equation}\label{eq:TI-RKHS}
\Hs=\Big\{f\in C(\Td;\R):\ \|f\|^2_{\Hs}=\sum_{n\in\Z^d}\frac{|\hat f(n)|^2}{\hat\kappa(n)}<\infty\Big\},\qquad\|\vartheta\|^2_{\Hsd}=\sum_{n\in\Z^d}\hat\kappa(n)\,|\hat\vartheta(n)|^2
\end{equation}
for every finite signed measure $\vartheta$. Real trigonometric polynomials belong to $\Hs$, which is therefore dense in $C(\Td)$, and \A{K} holds.
\end{lemma}

\begin{proof}
By~\ref{F1} and~\ref{F2}, $\sum_n\hat\kappa(n)=\kappa(0)=1$ and $\kappa=\sum_n\hat\kappa(n)e_n$ uniformly. Hence, for points $x_i$ and reals $a_i$, and for a finite signed measure $\vartheta$,
\[
\sum_{i,j}a_ia_j\kappa(x_i-x_j)=\sum_n\hat\kappa(n)\Big|\sum_ia_ie_n(x_i)\Big|^2\ge0,\qquad\iint k\dd\vartheta\dd\vartheta=\sum_n\hat\kappa(n)\,|\hat\vartheta(n)|^2 ,
\]
which gives positive semidefiniteness and the second formula in~\eqref{eq:TI-RKHS}. Let $H'$ be the space on the left of~\eqref{eq:TI-RKHS}, with the norm written there. By the Cauchy--Schwarz inequality,
\[
\sum_n|\hat f(n)|\le\Big(\sum_n\frac{|\hat f(n)|^2}{\hat\kappa(n)}\Big)^{1/2}\Big(\sum_n\hat\kappa(n)\Big)^{1/2}=\|f\|_{H'} ,
\]
so by~\ref{F2} the Fourier series of $f\in H'$ converges uniformly to $f$, and $\|f\|_\infty\le\|f\|_{H'}$. An $H'$-Cauchy sequence therefore converges uniformly, and its weighted coefficient sequences converge in $\ell^2$ to those of the limit; thus $H'$ is a Hilbert space of continuous functions. The function $k_y=\kappa(\cdot-y)$ has coefficients $\hat\kappa(n)\overline{e_n(y)}$, so
\[
\|k_y\|^2_{H'}=\sum_n\hat\kappa(n)=1,\qquad\langle f,k_y\rangle_{H'}=\sum_n\frac{\hat f(n)\,\hat\kappa(n)e_n(y)}{\hat\kappa(n)}=f(y)\quad(f\in H').
\]
Hence $k$ is the reproducing kernel of $H'$, and $H'=\Hs$ by the uniqueness part of the Moore--Aronszajn theorem~\cite{Aronszajn1950}. A real trigonometric polynomial has finitely many nonzero coefficients and belongs to $\Hs$; for $h\in C(\Td;\R)$, $\mathcal F_M*h$ is such a polynomial and converges uniformly to $h$.
\end{proof}

\begin{example}\label{ex:cost}
The cost $c(x,y)=\frac{1}{2\pi^2}\sum_{\ell=1}^d\big(1-\cos(2\pi(x_\ell-y_\ell))\big)$ is smooth, symmetric, nonnegative, vanishes exactly on the diagonal, and equals $|x-y|^2+O(|x-y|^4)$ near it, so it satisfies \A{R}. With $b=(2\pi^2\eps)^{-1}$ and $z=x-y$, its Gibbs kernel is $\kappa(z)=e^{-bd}\prod_\ell e^{b\cos(2\pi z_\ell)}$. Multiplying the absolutely convergent series of $e^{(b/2)e^{i\theta}}$ and $e^{(b/2)e^{-i\theta}}$ and collecting the terms with $p-q=j$,
\[
e^{b\cos\theta}=\sum_{p,q\ge0}\frac{(b/2)^{p+q}}{p!\,q!}e^{i(p-q)\theta}=\sum_{j\in\Z}I_{|j|}(b)\,e^{ij\theta},\qquad I_j(b)=\sum_{r=0}^\infty\frac{(b/2)^{2r+j}}{r!\,(r+j)!} .
\]
Hence
\begin{equation}\label{eq:kappa-hat}
\hat\kappa(n)=e^{-bd}\prod_{\ell=1}^dI_{|n_\ell|}(b)>0,\qquad n\in\Z^d,
\end{equation}
and \A{K} holds by \cref{lem:TI-RKHS}.
\end{example}

\begin{example}\label{ex:poisson}
Fix $r\in(0,1)$ and put $k_r(\theta)=(1-r)^2/(1-2r\cos(2\pi\theta)+r^2)$ for $\theta\in\mathbb{T}^1$. With $z=e^{2\pi i\theta}$, summing two geometric series gives
\[
\sum_{n\in\Z}r^{|n|}e^{2\pi in\theta}=\frac1{1-rz}+\frac{r\bar z}{1-r\bar z}=\frac{1-r^2}{1-2r\cos(2\pi\theta)+r^2}=\frac{1+r}{1-r}\,k_r(\theta),
\]
so $\hat k_r(n)=\frac{1-r}{1+r}\,r^{|n|}>0$. Since $(1-r)^2\le1-2r\cos(2\pi\theta)+r^2\le(1+r)^2$, with equality on the left only at $\theta=0$, we have $(1-r)^2/(1+r)^2\le k_r\le1=k_r(0)$ and $k_r<1$ off $0$. For the fixed $\eps$, let $c(x,y)=-\eps\sum_{\ell=1}^d\log k_r(x_\ell-y_\ell)$. Then $c$ is smooth, symmetric, nonnegative and zero exactly on the diagonal, and its Gibbs kernel is $\prod_\ell k_r(x_\ell-y_\ell)=\kappa(x-y)$ with $\hat\kappa(n)=\big(\frac{1-r}{1+r}\big)^dr^{|n|_1}>0$. Thus \A{R} holds, and by \cref{lem:TI-RKHS} so does \A{K}, with $\Hs=\{f\in C(\Td;\R):\sum_n|\hat f(n)|^2r^{-|n|_1}<\infty\}$.
\end{example}

\subsection{Admissible pairs and the law--flux topology}\label{sec:admissible}

\begin{definition}\label{def:adm}
An \emph{admissible pair} $(\rho,u)$ consists of a narrowly continuous curve $\rho\in C([0,T];\PT)$ with $\rho(0)=\rho_0$ and a Borel vector field $u:[0,T]\times\Td\to\R^d$ with finite kinetic action
\begin{equation}\label{eq:kinetic}
\Kin(\rho,u)=\frac12\int_0^T\!\!\int_{\Td}|u(t,x)|^2\dd\rho_t(x)\dd t<\infty,
\end{equation}
such that for every $t\in[0,T]$ and every $\zeta\in C^{1,2}([0,t]\times\Td)$,
\begin{equation}\label{eq:weakFP}
\int\zeta(t,x)\dd\rho_t(x)-\int\zeta(0,x)\dd\rho_0(x)=\int_0^t\!\!\int\big(\partial_s\zeta+a\Delta\zeta+u\cdot\nabla\zeta\big)\dd\rho_s\dd s .
\end{equation}
The set of admissible pairs is $\Adm$. Controls are identified when they agree $\rho_t\dd t$-a.e.
\end{definition}

Identity~\eqref{eq:weakFP} is the weak form of $\partial_t\rho-a\Delta\rho+\dvg(\rho u)=0$, $\rho(0)=\rho_0$; test functions on $[0,t]$ are allowed directly. By the Cauchy--Schwarz inequality in $L^2(\rho_t\otimes\dd t)$, a measure of mass $T$,
\begin{equation}\label{eq:L1-bound}
\int_0^T\!\!\int|u|\dd\rho_t\dd t\le\big(2T\,\Kin(\rho,u)\big)^{1/2},
\end{equation}
so the drift term in~\eqref{eq:weakFP} is absolutely integrable. The heat flow $\eta_t=\Theta_{at}*\rho_0$ gives the admissible pair $(\eta,0)$: $\eta_t$ is the law of $X_0+\sigma B_t$ modulo $\Z^d$, with $X_0\sim\rho_0$ independent of the Brownian motion $B$, and taking expectations in It\^o's formula~\cite[Section~3.3]{KaratzasShreve1991} for $\zeta(s,X_0+\sigma B_s)$, whose stochastic integral has a bounded integrand, gives~\eqref{eq:weakFP} with $u=0$.

\begin{lemma}\label{lem:FP-unique}
Let $b\in C^{\gamma/2,\gamma}([0,T]\times\Td;\R^d)$ for some $\gamma\in(0,1)$. Then there is at most one $\rho\in C([0,T];\PT)$ with $\rho(0)=\rho_0$ satisfying~\eqref{eq:weakFP} with $u=b$ for all $t$ and $\zeta$.
\end{lemma}

The proof, by duality with the backward Kolmogorov equation, is in \app{app:test}.

\begin{remark}\label{rem:superposition}
Let $u$ be bounded, continuous and Lipschitz in space uniformly in time, extended periodically to $\R^d$, and let $X_0\sim\rho_0$ be independent of a $d$-dimensional Brownian motion $B$. The equation $\ds\tilde X_t=u(t,\tilde X_t)\dd t+\sigma\dd B_t$, $\tilde X_0=X_0$, has a unique strong solution~\cite[Section~5.2]{KaratzasShreve1991}. For $\zeta\in C^{1,2}([0,t]\times\Td)$, It\^o's formula gives
\[
\zeta(t,\tilde X_t)-\zeta(0,\tilde X_0)=\int_0^t\big(\partial_s\zeta+a\Delta\zeta+u\cdot\nabla\zeta\big)(s,\tilde X_s)\dd s+\sigma\int_0^t\nabla\zeta(s,\tilde X_s)\cdot\dd B_s ,
\]
and the stochastic integral has zero expectation because $\nabla\zeta$ is bounded. Hence the laws $\rho_t$ of $\tilde X_t$ modulo $\Z^d$, which form a narrowly continuous curve starting at $\rho_0$, satisfy~\eqref{eq:weakFP}, and $(\rho,u)\in\Adm$ since $\Kin(\rho,u)\le\frac T2\|u\|_\infty^2$.
\end{remark}

With $\varrho=\rho_t\otimes\dd t$ and the flux $m=u\varrho$, completing the square gives, for every continuous field $\Psi$,
\[
\int\Psi\cdot\dd m-\frac12\int|\Psi|^2\dd\varrho=\frac12\int|u|^2\dd\varrho-\frac12\int|\Psi-u|^2\dd\varrho .
\]
Since continuous fields are dense in $L^2(\varrho;\R^d)$, the kinetic action is
\begin{equation}\label{eq:kinetic-dual}
\Kin(\varrho,m)=\sup_{\Psi\in C([0,T]\times\Td;\R^d)}\Big\{\int\Psi\cdot\dd m-\frac12\int|\Psi|^2\dd\varrho\Big\}.
\end{equation}
The right-hand side is defined for every finite measure $\varrho$ and finite vector measure $m$; it is finite only if $m=u\varrho$ with $u\in L^2(\varrho)$ (\cref{lem:weighted-flux}). As a supremum of narrowly continuous functions of $(\varrho,m)$, it is narrowly lower semicontinuous. A sequence of law--flux pairs $(\rho_n,m_n)$ converges to $(\rho,m)$ in the topology $\tau$ if
\begin{equation}\label{eq:tau}
\sup_{t\in[0,T]}\Wone(\rho_{n,t},\rho_t)\to0\quad\text{and}\quad\int\Psi\cdot\dd m_n\to\int\Psi\cdot\dd m\quad\text{for all }\Psi\in C([0,T]\times\Td;\R^d).
\end{equation}
The topology acts on the fluxes $m_n=u_n\varrho_n$, not on the controls in an unweighted space. The running cost, the penalized functional and the hard-constrained functional are
\begin{equation}\label{eq:functionals}
\begin{gathered}
\Ecal(\rho,u)=\Kin(\rho,u)+\int_0^TF(\rho_t)\dd t,\qquad J_C(\rho,u)=\Ecal(\rho,u)+C\,\Sk(\rho_T,\nu),\\
J_\infty(\rho,u)=\Ecal(\rho,u)\ \text{if }\rho_T=\nu,\qquad J_\infty(\rho,u)=+\infty\ \text{otherwise},
\end{gathered}
\end{equation}
on $\Adm$, and $+\infty$ outside $\Adm$. Through~\eqref{eq:kinetic-dual} they are regarded as functions of $(\rho,m)$. We write $V_C=\inf J_C$ and $V_\infty=\inf J_\infty\in(-\infty,+\infty]$. Since $|F|\le\frac12\|W\|_\infty$,
\begin{equation}\label{eq:E-lower}
\Ecal(\rho,u)\ge\Kin(\rho,u)-\frac T2\|W\|_\infty\qquad\text{for all }(\rho,u)\in\Adm .
\end{equation}

\begin{proposition}\label{prop:compactness}
Let $(\rho_n,u_n)\in\Adm$ satisfy $\Kin(\rho_n,u_n)\le K_0$ for all $n$. Then, for all $s,t$ and $n$,
\begin{equation}\label{eq:W1-holder}
\Wone(\rho_{n,t},\rho_{n,s})\le K_1|t-s|^{1/2},\qquad K_1=\sqrt{2K_0}+(2+a)\sqrt d,
\end{equation}
and a subsequence converges in $\tau$ to $(\rho,u\varrho)$ with $(\rho,u)\in\Adm$ and
\begin{equation}\label{eq:K-lsc}
\Kin(\rho,u)\le\liminf_{n\to\infty}\Kin(\rho_n,u_n).
\end{equation}
\end{proposition}

The proof is in \app{app:compactness}.

\subsection{Schr\"odinger potentials and Sinkhorn divergences}\label{sec:potentials}

In this subsection $c$ satisfies \A{R} and the marginals are arbitrary, possibly atomic, probability measures. Testing~\eqref{eq:OT-Sk} with the product coupling and using $c\ge0$ and $\KL\ge0$,
\begin{equation}\label{eq:OT-bounds}
0\le\OT(\mu,\eta)\le\|c\|_\infty,\qquad|\Sk(\mu,\eta)|\le\|c\|_\infty .
\end{equation}
First variations are understood modulo additive constants.

\subsubsection*{Soft transforms}\label{sec:soft}
Let $\Lc=\sup_{x,y}|\nabla_xc(x,y)|$, which by symmetry is also the Lipschitz constant of $c$ in its second variable, and $\Dc=\Lc D$. For $\eta\in\PT$ and $g\in C(\Td)$ let
\begin{equation}\label{eq:soft-transform}
(T_\eta g)(x)=-\eps\log Z_{g,\eta}(x),\qquad Z_{g,\eta}(x)=\int_{\Td}\exp\Big(\frac{g(y)-c(x,y)}{\eps}\Big)\dd\eta(y),
\end{equation}
and let $\gamma^{g,\eta}_x$ be the Gibbs probability measure with density $Z_{g,\eta}(x)^{-1}e^{(g(y)-c(x,y))/\eps}$ with respect to $\eta$. The transform reverses order and satisfies $T_\eta(g+s)=T_\eta g-s$ for constants $s$; hence $\|T_\eta g-T_\eta g'\|_\infty\le\|g-g'\|_\infty$. Since $c(x',y)\le c(x,y)+\Lc d(x,x')$, we have $Z_{g,\eta}(x')\ge e^{-\Lc d(x,x')/\eps}Z_{g,\eta}(x)$, and therefore
\begin{equation}\label{eq:soft-Lip}
\Lip(T_\eta g)\le\Lc,\qquad\osc(T_\eta g)\le\Dc\qquad\text{for all }g\in C(\Td),\ \eta\in\PT .
\end{equation}

\begin{lemma}\label{lem:soft}
For all $\eta\in\PT$ and $g,g'\in C(\Td)$,
\begin{equation}\label{eq:soft-contraction}
\osc(T_\eta g-T_\eta g')\le\kappa\,\osc(g-g'),\qquad\kappa=\tanh\Big(\frac{\Dc}{2\eps}\Big)<1 .
\end{equation}
Moreover $T_\eta g\in C^4(\Td)$, $\partial_iT_\eta g(x)=\int\partial_{x_i}c(x,y)\dd\gamma^{g,\eta}_x(y)$, and for $1\le|\alpha|\le4$ there are constants $m_\alpha$, depending only on $c$, $\eps$ and $d$, with $\|D^\alpha T_\eta g\|_\infty\le m_\alpha$ for all $g$ and $\eta$.
\end{lemma}

The contraction is the Birkhoff--Hopf theorem~\cite{Birkhoff1957,Bushell1973} applied to the projective diameter of $\Kop$, as in~\cite[Proposition~13]{DeligiannidisDeBortoliDoucet2024}; the derivative bounds follow by differentiating under the integral. The proof is in \app{app:soft-proof}.

\begin{proposition}\label{prop:potentials}
For all $\mu,\eta\in\PT$ there are $f_{\mu,\eta},g_{\mu,\eta}\in C(\Td)$ with
\begin{equation}\label{eq:schrodinger-system}
f_{\mu,\eta}=T_\eta g_{\mu,\eta},\qquad g_{\mu,\eta}=T_\mu f_{\mu,\eta}\qquad\text{on all of }\Td,
\end{equation}
and every continuous solution of~\eqref{eq:schrodinger-system} is of the form $(f_{\mu,\eta}+s,g_{\mu,\eta}-s)$, $s\in\R$. The coupling $\exp((f_{\mu,\eta}\oplus g_{\mu,\eta}-c)/\eps)\,\mu\otimes\eta$ is the unique minimizer in~\eqref{eq:OT-Sk}, and
\begin{equation}\label{eq:weak-duality}
\OT(\mu,\eta)=\int f_{\mu,\eta}\dd\mu+\int g_{\mu,\eta}\dd\eta=\max_{f,g\in C(\Td)}\Big\{\int f\dd\mu+\int g\dd\eta-\eps\iint\big(e^{(f\oplus g-c)/\eps}-1\big)\dd\mu\dd\eta\Big\}.
\end{equation}
By \cref{lem:soft} and~\eqref{eq:soft-Lip}, $f_{\mu,\eta},g_{\mu,\eta}\in C^4(\Td)$ are $\Lc$-Lipschitz.
\end{proposition}

Existence, duality and uniqueness $(\mu,\eta)$-a.e.\ up to constants are~\cite[Proposition~1]{FeydyEtAl2019}, and the extension through soft transforms is~\cite[Proposition~2]{FeydyEtAl2019}; see also~\cite{PeyreCuturi2019}. A continuous solution of~\eqref{eq:schrodinger-system} maximizes the concave functional in~\eqref{eq:weak-duality}, since both of its partial first variations vanish there, and maximizers satisfying~\eqref{eq:schrodinger-system} everywhere are unique up to constants by~\cite[Supplementary Proposition~11]{FeydyEtAl2019}.

For the diagonal problem there is a unique \emph{self-potential} $p_\mu\in C^4(\Td)$ with $p_\mu=T_\mu p_\mu$, and $\OT(\mu,\mu)=2\int p_\mu\dd\mu$ (\app{app:self}). Following~\cite[Proposition~3]{FeydyEtAl2019} and~\cite{SejourneEtAl2023}, put $\beta_\mu=e^{p_\mu/\eps}\mu$ and $\omega_\mu=e^{-p_\mu/\eps}$. The self-equation $p_\mu=T_\mu p_\mu$ reads $\omega_\mu=\Kop\beta_\mu$; hence, under \A{R} alone,
\begin{equation}\label{eq:transformed}
\omega_\mu=\Kop\beta_\mu,\qquad\mu=\omega_\mu\beta_\mu,\qquad\iint k\dd\beta_\mu\dd\beta_\mu=\int\omega_\mu\dd\beta_\mu=1 .
\end{equation}
Under \A{K} the last identity reads $\|\beta_\mu\|_{\Hsd}=1$. Since $k\ge e^{-\|c\|_\infty/\eps}$ and $\beta_\mu\ge0$, it also gives $1\ge e^{-\|c\|_\infty/\eps}\beta_\mu(\Td)^2$, that is,
\begin{equation}\label{eq:transformed-bounds}
\beta_\mu(\Td)\le\mst:=e^{\|c\|_\infty/(2\eps)}\qquad\text{for every }\mu\in\PT .
\end{equation}

\begin{lemma}\label{lem:OT-Lipschitz}
Assume \A{R}. For all $\mu,\mu',\eta,\eta'\in\PT$,
\begin{equation}\label{eq:OT-Lipschitz}
\begin{aligned}
|\OT(\mu,\eta)-\OT(\mu',\eta')|&\le\Lc\big(\Wone(\mu,\mu')+\Wone(\eta,\eta')\big),\\
|\Sk(\mu,\eta)-\Sk(\mu',\eta')|&\le2\Lc\big(\Wone(\mu,\mu')+\Wone(\eta,\eta')\big).
\end{aligned}
\end{equation}
In particular $\Sk$ is jointly continuous on $\PT\times\PT$.
\end{lemma}

\begin{proof}
Let $(f,g)$ and $(f',g')$ be potentials of $(\mu,\eta)$ and $(\mu',\eta)$. By~\eqref{eq:schrodinger-system}, $f=T_\eta g$ on all of $\Td$, that is,
\[
\int_{\Td}\exp\Big(\frac{f(x)+g(y)-c(x,y)}{\eps}\Big)\dd\eta(y)=1\qquad\text{for every }x\in\Td ,
\]
so the exponential term of~\eqref{eq:weak-duality} vanishes for the pair $(f,g)$ and the marginals $(\bar\mu,\eta)$, for every $\bar\mu\in\PT$. Using $(f,g)$ as a competitor in~\eqref{eq:weak-duality} for $(\mu',\eta)$, and $(f',g')$ for $(\mu,\eta)$,
\[
\begin{aligned}
\OT(\mu',\eta)&\ge\int f\dd\mu'+\int g\dd\eta=\OT(\mu,\eta)+\int f\dd(\mu'-\mu),\\
\OT(\mu,\eta)&\ge\int f'\dd\mu+\int g'\dd\eta=\OT(\mu',\eta)-\int f'\dd(\mu'-\mu).
\end{aligned}
\]
Hence $\int f\dd(\mu'-\mu)\le\OT(\mu',\eta)-\OT(\mu,\eta)\le\int f'\dd(\mu'-\mu)$. Since $f$ and $f'$ are $\Lc$-Lipschitz (\cref{prop:potentials}), the Kantorovich--Rubinstein formula gives $|\OT(\mu',\eta)-\OT(\mu,\eta)|\le\Lc\Wone(\mu,\mu')$. As $c$ is symmetric, $\OT(\mu,\eta)=\OT(\eta,\mu)$, so the same bound holds in the second argument, and with $\delta_1=\Wone(\mu,\mu')$, $\delta_2=\Wone(\eta,\eta')$,
\begin{align*}
|\OT(\mu,\eta)-\OT(\mu',\eta')|&\le|\OT(\mu,\eta)-\OT(\mu',\eta)|+|\OT(\mu',\eta)-\OT(\mu',\eta')|\\
&\le\Lc(\delta_1+\delta_2),\\
|\Sk(\mu,\eta)-\Sk(\mu',\eta')|&\le\Lc(\delta_1+\delta_2)+\tfrac12\Lc\cdot2\delta_1+\tfrac12\Lc\cdot2\delta_2=2\Lc(\delta_1+\delta_2).\qedhere
\end{align*}
\end{proof}

\subsubsection*{The terminal derivative}\label{sec:terminal}
Fix $\nu\in\PT$ and define
\begin{equation}\label{eq:h}
\hnu(\mu)=f_{\mu,\nu}-p_\mu-\int_{\Td}(f_{\mu,\nu}-p_\mu)\dd x,\qquad\mu\in\PT .
\end{equation}
It does not depend on the gauge of $(f_{\mu,\nu},g_{\mu,\nu})$. Its normalization is immaterial when it is paired with signed measures of zero mass, but it fixes the terminal value of the backward equation in~\eqref{eq:system}.

\begin{lemma}\label{lem:terminal-derivative}
Assume \A{R}. There are constants $M_h$ and $L_h$, depending only on $c$, $\eps$ and $d$, such that for all $\mu,\mu',\nu\in\PT$,
\begin{equation}\label{eq:h-stability}
\|\hnu(\mu)\|_{C^3}\le M_h,\qquad\Lip\big(\hnu(\mu)\big)\le2\Lc,\qquad\|\hnu(\mu)-\hnu(\mu')\|_\infty\le L_h\,\Wone(\mu,\mu'),
\end{equation}
where $\|f\|_{C^3}=\sum_{|\alpha|\le3}\|D^\alpha f\|_\infty$. Moreover, for $\mu_t=(1-t)\mu+t\mu'$,
\begin{equation}\label{eq:first-variation}
\frac{\ds}{\ds t}\Sk(\mu_t,\nu)\Big|_{t=0^+}=\int_{\Td}\hnu(\mu)\dd(\mu'-\mu).
\end{equation}
\end{lemma}

The proof is in \app{app:terminal-proof}. Formula~\eqref{eq:first-variation} is the gradient formula of~\cite[Proposition~2]{FeydyEtAl2019}, and the $C^3$ bound follows from \cref{lem:soft}. Continuity of $\mu\mapsto\hnu(\mu)$ in $C(\Td)$ also follows from the uniform convergence of normalized potentials under weak convergence of the marginals~\cite[Supplementary Proposition~13]{FeydyEtAl2019}; the quantitative bound in~\eqref{eq:h-stability} is obtained from the contraction~\eqref{eq:soft-contraction}, along the lines of~\cite[Section~4]{DeligiannidisDeBortoliDoucet2024}. The constants do not depend on $\nu$, so they apply to the empirical targets of \cref{sec:empirical}.

\subsubsection*{Convexity and the transformed-kernel inequality}\label{sec:convexity}

\begin{lemma}\label{lem:convexity}
Assume \A{R} and \A{K}. Then $\mu\mapsto\OT(\mu,\mu)$ is concave on $\PT$, and for every $\nu\in\PT$ the map $\mu\mapsto\Sk(\mu,\nu)$ is convex.
\end{lemma}

The first statement is the convexity of the Sinkhorn negentropy $-\frac12\OT(\mu,\mu)$~\cite[Proposition~4]{FeydyEtAl2019}. It is proved there for a Gibbs kernel that is \emph{positive universal}: positive semidefinite, $\sum_{i,j}a_ia_jk(x_i,x_j)\ge0$ for all points $x_i$ and reals $a_i$, with a reproducing kernel Hilbert space dense in $C(\Td)$. This is \A{K}. It is a different property from the pointwise positivity $k>0$, which holds for every cost and implies neither positive semidefiniteness nor density. By~\eqref{eq:weak-duality}, $\OT(\cdot,\nu)$ is a pointwise supremum of affine functions of $\mu$, hence convex without \A{K}. Thus $\Sk(\cdot,\nu)$ is convex; see also~\cite[Theorem~1]{FeydyEtAl2019} and~\cite[Theorem~5]{SejourneEtAl2023}. The convexity holds in each argument separately, for the other one fixed, which is the only form used below. For $\mu,\bar\rho\in\PT$ define the Bregman remainder
\begin{equation}\label{eq:bregman}
\Breg{\mu}{\bar\rho}=\Sk(\mu,\nu)-\Sk(\bar\rho,\nu)-\int\hnu(\bar\rho)\dd(\mu-\bar\rho).
\end{equation}
Under \A{K}, $\chi(t)=\Sk((1-t)\bar\rho+t\mu,\nu)$ is convex on $[0,1]$, and $\chi'(0^+)=\int\hnu(\bar\rho)\dd(\mu-\bar\rho)$ by~\eqref{eq:first-variation}. Difference quotients of a convex function are nondecreasing, so $\chi'(0^+)\le\chi(1)-\chi(0)$, that is,
\begin{equation}\label{eq:bregman-nonneg}
\Breg{\mu}{\bar\rho}\ge0 .
\end{equation}

\begin{proposition}\label{prop:TKI}
Assume \A{R} and \A{K}. For all $\mu,\eta\in\PT$,
\begin{equation}\label{eq:TKI}
\Sk(\mu,\eta)\ge\frac\eps2\|\beta_\mu-\beta_\eta\|^2_{\Hsd}.
\end{equation}
In particular $\Sk\ge0$, with equality only if $\mu=\eta$, and $\Sk(\mu_n,\eta)\to0$ if and only if $\mu_n\to\eta$ narrowly.
\end{proposition}

Inequality~\eqref{eq:TKI} is the counterpart for balanced transport of~\cite[Proposition~16]{SejourneEtAl2023}, which is stated for Sinkhorn divergences between positive measures with the same constant $\eps/2$, the transformed measures $e^{p_\mu/\eps}\mu$ built from the symmetric potentials, and the norm $\|\vartheta\|^2_{k}=\iint k\dd\vartheta\dd\vartheta$; the proof there, by suboptimality of the pair of symmetric potentials in the dual problem, is the one given in \app{app:TKI-proof} in the present normalization~\eqref{eq:transformed}, together with definiteness. The equivalence with narrow convergence is part of~\cite[Theorem~1]{FeydyEtAl2019}. Thus, under \A{K}, $\Sk$ is a nonnegative, definite divergence that characterizes narrow convergence. It is not a distance: no triangle inequality is available or used.

\begin{remark}\label{rem:why-sinkhorn}
Kernel discrepancies and transport costs respond differently to a displacement of mass. For $k(x,y)=\kappa(x-y)$ as in \cref{lem:TI-RKHS} and $T_z(x)=x+z$ modulo $\Z^d$, the coefficients of $(T_z)_\#\mu$ are $e^{-2\pi in\cdot z}\hat\mu(n)$, so \eqref{eq:TI-RKHS} gives
\[
\big\|\mu-(T_z)_\#\mu\big\|^2_{\Hsd}=2\sum_{n\in\Z^d}\hat\kappa(n)\big[1-\cos(2\pi n\cdot z)\big]\,|\hat\mu(n)|^2 :
\]
a squared maximum mean discrepancy registers the shift through the kernel coefficients and the spectrum of $\mu$, frequency by frequency. A transport cost is computed from couplings and charges the ground cost $c$ of moving mass. Feydy et al.~\cite[Section~1.2 and Figures~4--5]{FeydyEtAl2019} discuss this difference and illustrate, on gradient flows of sampled measures, its effect on particle motions and gradients. Here $\Sk$ is used for the properties proved above: $\Sk(\nu,\nu)=0$ by debiasing, joint narrow continuity (\cref{lem:OT-Lipschitz}), nonnegativity and separation under \A{K} (\cref{prop:TKI}), and a first variation bounded in $C^3$ uniformly in the measures (\cref{lem:terminal-derivative}), which gives a classical terminal condition for the backward equation. Maximum mean discrepancies with suitable kernels also separate measures and metrize narrow convergence.
\end{remark}

\subsection{Formal derivation of the optimality system}\label{sec:formal}

The following computation is formal. Assume that $\rho$ has a smooth, strictly positive density, that $u$ and $\phi$ are smooth, and that $\vartheta$ is a smooth curve of signed densities with $\vartheta_0=0$, $\int\vartheta_t\dd x=0$ and $|\vartheta_t|\le\rho_t$, so that $\rho+s\vartheta$ is a curve of probability densities for $|s|\le1$. By~\eqref{eq:weakFP} with $\zeta=\phi$ and $t=T$, the Lagrangian
\[
\mathcal L(\rho,u,\phi)=J_C(\rho,u)+\int_0^T\!\!\int\big(\partial_t\phi+a\Delta\phi+u\cdot\nabla\phi\big)\dd\rho_t\dd t-\int\phi(T)\dd\rho_T+\int\phi(0)\dd\rho_0
\]
coincides with $J_C$ on admissible pairs. Since $\frac12|u|^2+u\cdot\nabla\phi=\frac12|u+\nabla\phi|^2-\frac12|\nabla\phi|^2$, minimization in $u$ gives $u=-\nabla\phi$. By~\eqref{eq:F-expansion}, and by~\eqref{eq:first-variation} applied to $\mu'=\rho_T+\vartheta_T$ and to $\mu'=\rho_T-\vartheta_T$, which gives the derivative from both sides,
\[
\frac{\ds}{\ds s}\mathcal L(\rho+s\vartheta,-\nabla\phi,\phi)\Big|_{s=0}=\int_0^T\!\!\int\Big(\partial_t\phi+a\Delta\phi-\tfrac12|\nabla\phi|^2+W*\rho_t\Big)\dd\vartheta_t\dd t+\int\big(C\hnu(\rho_T)-\phi(T)\big)\dd\vartheta_T .
\]
This vanishes for all such $\vartheta$ if and only if the first bracket depends on $t$ only and $\phi(T)-C\hnu(\rho_T)$ is constant. Adding to $\phi$ a function of $t$, which does not change $\nabla\phi$, gives~\eqref{eq:system}. The rigorous statements are \cref{thm:existence,thm:verification}; they do not rely on this derivation.

\section{The finite-penalty problem}\label{sec:finite}

In this section $C>0$ and $\nu\in\PT$ are fixed, and $\nu$ may be atomic. Under \A{R}, the system~\eqref{eq:system} has a solution (\cref{thm:existence}) and $J_C$ attains its minimum (\cref{lem:existence-any}); under \A{R}, \A{CV} and \A{K}, the solution is the unique minimizer (\cref{thm:verification}).

\subsection{The frozen backward equation}\label{sec:frozen}

A \emph{terminal map} is a map $\Gmap:\PT\to C^3(\Td)$, continuous from $(\PT,\Wone)$ to $(C(\Td),\|\cdot\|_\infty)$, with
\begin{equation}\label{eq:Gmap}
\Mgen=\sup_{\mu\in\PT}\|\Gmap(\mu)\|_{C^3}<\infty .
\end{equation}
Put $\Lgen=\sup_\mu\|\nabla\Gmap(\mu)\|_\infty\le\Mgen$. By \cref{lem:terminal-derivative}, $\Gmap=C\hnu$ is a terminal map with $\Mgen\le CM_h$ and $\Lgen\le2C\Lc$.

Let $r\in C([0,T];\PT)$ be a trial law curve, and put $F_r(t,x)=(W*r_t)(x)$ and $G_r=\Gmap(r_T)$. For $w>0$ of class $C^{1,2}$ and $\phi=-2a\log w$, we have $\nabla\phi=-2a\nabla w/w$ and $\Delta\phi=-2a(\Delta w/w-|\nabla w|^2/w^2)$, so
\[
-\partial_t\phi-a\Delta\phi+\frac12|\nabla\phi|^2=\frac{2a\,\partial_tw}{w}+2a^2\Big(\frac{\Delta w}{w}-\frac{|\nabla w|^2}{w^2}\Big)+2a^2\frac{|\nabla w|^2}{w^2}=\frac{2a}{w}\big(\partial_tw+a\Delta w\big).
\]
Hence the Hopf--Cole map $w\mapsto-2a\log w$ is a bijection between positive $C^{1,2}$ solutions of the linear problem
\begin{equation}\label{eq:frozen-linear}
\partial_tw_r+a\Delta w_r-\frac{F_r}{2a}\,w_r=0,\qquad w_r(T)=\exp\Big(-\frac{G_r}{2a}\Big),
\end{equation}
and $C^{1,2}$ solutions of the frozen backward equation
\begin{equation}\label{eq:frozen-HJB}
-\partial_t\phi_r-a\Delta\phi_r+\tfrac12|\nabla\phi_r|^2=F_r,\qquad\phi_r(T)=G_r .
\end{equation}

\begin{lemma}\label{lem:frozen}
Assume \A{R}, let $\Gmap$ be a terminal map, fix $K_0>0$, and let $r\in C([0,T];\PT)$ satisfy $\Wone(r_t,r_s)\le K_0|t-s|^{1/2}$. Then~\eqref{eq:frozen-linear} has a unique classical solution $w_r$. It is strictly positive, and $\phi_r=-2a\log w_r$ belongs to $C^{1+\gamma/2,2+\gamma}([0,T]\times\Td)$ for every $\gamma\in(0,1)$, with a norm bounded in terms of $\Mgen$, $K_0$, $\gamma$ and the data, independently of $r$. Moreover,
\begin{equation}\label{eq:gradient-bound}
\|\nabla\phi_r\|_{L^\infty([0,T]\times\Td)}\le\Lgen+T\|\nabla W\|_\infty,
\end{equation}
a bound that does not depend on $K_0$.
\end{lemma}

\begin{proof}
Existence, uniqueness and the Schauder bounds are proved in \app{app:frozen}, where it is also shown that every solution in $C^{1,2}([0,T)\times\Td)\cap C([0,T]\times\Td)$ has the Feynman--Kac representation
\begin{equation}\label{eq:FK-rep}
w_r(t,x)=\Ex\big[\exp I_r(t,x)\big],\qquad I_r(t,x)=-\frac1{2a}G_r\big(x+\sigma B_{T-t}\big)-\frac1{2a}\int_t^TF_r\big(s,x+\sigma B_{s-t}\big)\dd s,
\end{equation}
with $B$ a Brownian motion in $\R^d$ and positions taken modulo $\Z^d$. Fix $t$ and $x,y\in\Td$. Since $d(x+z,y+z)=d(x,y)$, $\Lip(G_r)\le\Lgen$ and
\[
|F_r(s,x)-F_r(s,y)|\le\int|W(x-y')-W(y-y')|\dd r_s(y')\le\|\nabla W\|_\infty\,d(x,y),
\]
we get, pathwise,
\[
|I_r(t,x)-I_r(t,y)|\le\frac1{2a}\big(\Lgen+(T-t)\|\nabla W\|_\infty\big)d(x,y)\le\frac{\Lambda}{2a}\,d(x,y),\qquad\Lambda:=\Lgen+T\|\nabla W\|_\infty .
\]
Taking expectations in~\eqref{eq:FK-rep}, then exchanging $x$ and $y$,
\[
\begin{aligned}
w_r(t,x)&\le e^{\Lambda d(x,y)/(2a)}\,w_r(t,y),\\
|\phi_r(t,x)-\phi_r(t,y)|&=2a\,\big|\log w_r(t,x)-\log w_r(t,y)\big|\le\Lambda\,d(x,y).
\end{aligned}
\]
Since $\phi_r(t,\cdot)\in C^1(\Td)$, this is~\eqref{eq:gradient-bound}.
\end{proof}

\subsection{Solutions at every penalty level}\label{sec:existence}

\begin{theorem}[Existence of solutions]\label{thm:existence}
Assume \A{R}. For every $C>0$ and every $\nu\in\PT$, the system~\eqref{eq:system} has a solution $(\phi_C,\rho_C)$ such that:
\begin{enumerate}[label=\textup{(\roman*)}]
\item $\phi_C\in C^{1+\gamma/2,2+\gamma}([0,T]\times\Td)$ for every $\gamma\in(0,1)$, and $\phi_C$ satisfies the backward equation and $\phi_C(T)=C\hnu(\rho_C(T))$ classically;
\item $\|\nabla\phi_C\|_\infty\le B_C:=2C\Lc+T\|\nabla W\|_\infty$;
\item $\rho_C$ is the law curve of the unique strong solution of $\ds X_t=-\nabla\phi_C(t,X_t)\dd t+\sigma\dd B_t$, $X_0\sim\rho_0$, and $(\rho_C,-\nabla\phi_C)\in\Adm$ with $\Kin(\rho_C,-\nabla\phi_C)\le\frac T2B_C^2$;
\item for every $\delta\in(0,T]$, $\rho_{C,t}$ has a density that is classical and strictly positive on $[\delta,T]\times\Td$.
\end{enumerate}
More generally, \textup{(i)--(iv)} hold for the terminal condition $\phi(T)=\Gmap(\rho_T)$, for any terminal map $\Gmap$, with $\Lgen$ in place of $2C\Lc$.
\end{theorem}

At $t=0$ the density is $\rho_0$, which is only H\"older continuous and may vanish. The FP equation holds weakly on $[0,T]$ and classically on $(0,T]\times\Td$.

\begin{proof}
We treat a general terminal map; for~\eqref{eq:system}, $\Gmap=C\hnu$ and $\Lgen\le2C\Lc$.

\emph{Step 1: the trial set.} Put $B=\Lgen+T\|\nabla W\|_\infty$ and $K_0=BT^{1/2}+\sigma\sqrt d$, and let
\begin{equation}\label{eq:trial-set}
\mathcal C=\big\{r\in C([0,T];\PT):\ r_0=\rho_0,\ \Wone(r_t,r_s)\le K_0|t-s|^{1/2}\text{ for all }s,t\in[0,T]\big\},
\end{equation}
with the distance $\sup_t\Wone(r_t,r'_t)$. The constant $B$ comes from~\eqref{eq:gradient-bound}, which does not involve $K_0$. The constant curve $\rho_0$ lies in $\mathcal C$. For $r,r'\in\mathcal C$ and $\theta\in[0,1]$, the Kantorovich--Rubinstein formula gives
\[
\Wone\big(\theta r_t+(1-\theta)r'_t,\,\theta r_s+(1-\theta)r'_s\big)\le\theta\Wone(r_t,r_s)+(1-\theta)\Wone(r'_t,r'_s)\le K_0|t-s|^{1/2},
\]
so $\mathcal C$ is convex. The space $(\PT,\Wone)$ is compact and the curves in $\mathcal C$ are equicontinuous, so $\mathcal C$ is relatively compact by the Arzel\`a--Ascoli theorem. It is closed: if $r^n\in\mathcal C$ and $\sup_\theta\Wone(r^n_\theta,r_\theta)\to0$, then $r_0=\rho_0$ and
\[
\begin{aligned}
\Wone(r_t,r_s)&\le\Wone(r_t,r^n_t)+\Wone(r^n_t,r^n_s)+\Wone(r^n_s,r_s)\\
&\le2\sup_\theta\Wone(r_\theta,r^n_\theta)+K_0|t-s|^{1/2}\xrightarrow[n\to\infty]{}K_0|t-s|^{1/2}.
\end{aligned}
\]
Hence $\mathcal C$ is nonempty, convex and compact.

\emph{Step 2: the map and its invariance.} For $r\in\mathcal C$, \cref{lem:frozen} gives $\phi_r\in C^{1+\gamma/2,2+\gamma}$ with $\|\nabla\phi_r\|_\infty\le B$ and $\|D^2\phi_r\|_\infty<\infty$. The drift $-\nabla\phi_r$ is bounded, continuous and Lipschitz in space, so by \cref{rem:superposition} the lifted equation $\ds\tilde X^r_t=-\nabla\phi_r(t,\tilde X^r_t)\dd t+\sigma\dd B_t$, $\tilde X^r_0\sim\rho_0$, has a unique strong solution; let $X^r_t$ be its projection onto $\Td$ and $\Phi(r)_t=\Law(X^r_t)$. Then $\Phi(r)_0=\rho_0$, and coupling $\Phi(r)_s$ and $\Phi(r)_t$ through $(X^r_s,X^r_t)$, for $s<t$,
\[
\begin{aligned}
\Wone\big(\Phi(r)_t,\Phi(r)_s\big)&\le\Ex|\tilde X^r_t-\tilde X^r_s|\le\Ex\int_s^t|\nabla\phi_r(\theta,\tilde X^r_\theta)|\dd\theta+\sigma\big(\Ex|B_t-B_s|^2\big)^{1/2}\\
&\le B(t-s)+\sigma\sqrt{d(t-s)}\le\big(BT^{1/2}+\sigma\sqrt d\big)(t-s)^{1/2}=K_0(t-s)^{1/2}.
\end{aligned}
\]
Thus $\Phi(\mathcal C)\subset\mathcal C$.

\emph{Step 3: fixed point.} In \app{app:existence}, $\mathcal C$ is identified with a nonempty, convex, compact subset of the Banach space $C([0,T];\mathcal M_{BL})$, whose norm is equivalent on $\mathcal C$ to $\sup_t\Wone$, and $\Phi:\mathcal C\to\mathcal C$ is shown to be continuous. By Schauder's theorem, a continuous map of a nonempty compact convex subset of a Banach space into itself has a fixed point: there is $\rho_C\in\mathcal C$ with $\Phi(\rho_C)=\rho_C$.

\emph{Step 4: conclusion.} Put $\phi_C=\phi_{\rho_C}$. It solves~\eqref{eq:frozen-HJB} with $r=\rho_C$, that is, the backward equation with $\phi_C(T)=\Gmap(\rho_C(T))$, and \textup{(i)--(ii)} follow from \cref{lem:frozen}. By \cref{rem:superposition}, $\rho_C=\Phi(\rho_C)$ satisfies~\eqref{eq:weakFP} with $u=-\nabla\phi_C$, and $\Kin(\rho_C,-\nabla\phi_C)\le\frac T2\|\nabla\phi_C\|_\infty^2\le\frac T2B^2$; this is \textup{(iii)}. Part \textup{(iv)} is proved in \app{app:existence}.
\end{proof}

\subsection{Existence of minimizers}\label{sec:minimizers}

\begin{proposition}[Existence of minimizers]\label{lem:existence-any}
Assume \A{R}. For every $C>0$ and every $\nu\in\PT$, $J_C$ attains its minimum $V_C$ on $\Adm$, and every minimizer satisfies $\Kin(\rho,u)\le T\|W\|_\infty+2C\|c\|_\infty$.
\end{proposition}

\begin{proof}
By $|F|\le\frac12\|W\|_\infty$, \eqref{eq:OT-bounds} and the admissibility of the heat-flow pair $(\eta,0)$, for which $\Kin(\eta,0)=0$,
\begin{equation}\label{eq:VC-upper}
V_C\le J_C(\eta,0)\le\frac T2\|W\|_\infty+C\|c\|_\infty,\qquad J_C(\rho,u)\ge\Kin(\rho,u)-\frac T2\|W\|_\infty-C\|c\|_\infty\quad\text{on }\Adm .
\end{equation}
Let $(\rho_n,u_n)\in\Adm$ with $J_C(\rho_n,u_n)\to V_C$ and $J_C(\rho_n,u_n)\le V_C+1$. By~\eqref{eq:VC-upper},
\[
\Kin(\rho_n,u_n)\le V_C+1+\frac T2\|W\|_\infty+C\|c\|_\infty\le1+T\|W\|_\infty+2C\|c\|_\infty .
\]
By \cref{prop:compactness}, a subsequence, not relabelled, converges in $\tau$ to $(\rho,u\varrho)$ with $(\rho,u)\in\Adm$ and $\Kin(\rho,u)\le\liminf_n\Kin(\rho_n,u_n)$. Since $\sup_t\Wone(\rho_{n,t},\rho_t)\to0$, \eqref{eq:F-Lip} and \cref{lem:OT-Lipschitz} give
\[
\int_0^TF(\rho_{n,t})\dd t\to\int_0^TF(\rho_t)\dd t,\qquad|\Sk(\rho_{n,T},\nu)-\Sk(\rho_T,\nu)|\le2\Lc\Wone(\rho_{n,T},\rho_T)\to0 .
\]
Therefore
\[
J_C(\rho,u)\le\liminf_{n\to\infty}\Kin(\rho_n,u_n)+\lim_{n\to\infty}\Big(\int_0^TF(\rho_{n,t})\dd t+C\,\Sk(\rho_{n,T},\nu)\Big)=\lim_{n\to\infty}J_C(\rho_n,u_n)=V_C ,
\]
and $(\rho,u)$ is a minimizer. For any minimizer, \eqref{eq:VC-upper}, $|F|\le\frac12\|W\|_\infty$ and $\Sk\ge-\|c\|_\infty$ give
\[
\Kin(\rho,u)=V_C-\int_0^TF(\rho_t)\dd t-C\,\Sk(\rho_T,\nu)\le\Big(\frac T2\|W\|_\infty+C\|c\|_\infty\Big)+\frac T2\|W\|_\infty+C\|c\|_\infty .\qedhere
\]
\end{proof}

\subsection{Verification and uniqueness}\label{sec:verification}

The next identity holds for any classical solution of the backward equation, whatever its terminal value. It is used for the penalized problem and for the hard problem (\cref{sec:multiplier}).

\begin{proposition}\label{prop:basic-identity}
Assume \A{R}. Let $\bar\phi\in C^{1+\gamma/2,2+\gamma}([0,T]\times\Td)$ for some $\gamma\in(0,1)$, and let $\bar\rho\in C([0,T];\PT)$ be such that $(\bar\rho,\bar u)\in\Adm$ with $\bar u=-\nabla\bar\phi$ and
\begin{equation}\label{eq:basic-HJB}
-\partial_t\bar\phi-a\Delta\bar\phi+\tfrac12|\nabla\bar\phi|^2=W*\bar\rho_t\qquad\text{in }(0,T)\times\Td .
\end{equation}
Then for every $(\rho,u)\in\Adm$,
\begin{equation}\label{eq:verif-E}
\Ecal(\rho,u)-\Ecal(\bar\rho,\bar u)=-\int\bar\phi(T)\dd(\rho_T-\bar\rho_T)+\frac12\int_0^T\!\!\int_{\Td}|u-\bar u|^2\dd\rho_t\dd t+\frac12\int_0^T\Qw(\rho_t-\bar\rho_t)\dd t .
\end{equation}
\end{proposition}

The squared error in~\eqref{eq:verif-E} is weighted by $\rho_t$, the law of the competitor.

\begin{proof}
\emph{Step 1: testing.} The function $\zeta=\bar\phi$ is admissible in~\eqref{eq:weakFP} at $t=T$, for $(\rho,u)$ and for $(\bar\rho,\bar u)$; both curves start at $\rho_0$, and all integrals are finite by~\eqref{eq:L1-bound}. Thus
\[
\begin{aligned}
\int\bar\phi(T)\dd\rho_T-\int\bar\phi(0)\dd\rho_0&=\int_0^T\!\!\int\big(\partial_t\bar\phi+a\Delta\bar\phi+u\cdot\nabla\bar\phi\big)\dd\rho_t\dd t,\\
\int\bar\phi(T)\dd\bar\rho_T-\int\bar\phi(0)\dd\rho_0&=\int_0^T\!\!\int\big(\partial_t\bar\phi+a\Delta\bar\phi+\bar u\cdot\nabla\bar\phi\big)\dd\bar\rho_t\dd t .
\end{aligned}
\]
Subtracting, and inserting~\eqref{eq:basic-HJB} in the form $\partial_t\bar\phi+a\Delta\bar\phi=\frac12|\nabla\bar\phi|^2-W*\bar\rho_t$,
\begin{equation}\label{eq:basic-step1}
\begin{aligned}
\int\bar\phi(T)\dd(\rho_T-\bar\rho_T)&=\int_0^T\!\!\int\Big(\tfrac12|\nabla\bar\phi|^2+u\cdot\nabla\bar\phi\Big)\dd\rho_t\dd t-\int_0^T\!\!\int\Big(\tfrac12|\nabla\bar\phi|^2+\bar u\cdot\nabla\bar\phi\Big)\dd\bar\rho_t\dd t\\
&\quad-\int_0^T\!\!\int(W*\bar\rho_t)\dd(\rho_t-\bar\rho_t)\dd t .
\end{aligned}
\end{equation}

\emph{Step 2: completing the squares.} Since $\bar u=-\nabla\bar\phi$,
\[
\tfrac12|u|^2+\tfrac12|\nabla\bar\phi|^2+u\cdot\nabla\bar\phi=\tfrac12|u+\nabla\bar\phi|^2=\tfrac12|u-\bar u|^2,\qquad\tfrac12|\bar u|^2+\tfrac12|\nabla\bar\phi|^2+\bar u\cdot\nabla\bar\phi=\tfrac12|\bar u+\nabla\bar\phi|^2=0 .
\]
Adding $\Kin(\rho,u)-\Kin(\bar\rho,\bar u)=\frac12\int_0^T\!\int|u|^2\dd\rho_t\dd t-\frac12\int_0^T\!\int|\bar u|^2\dd\bar\rho_t\dd t$ to both sides of~\eqref{eq:basic-step1} therefore gives
\begin{equation}\label{eq:basic-step2}
\Kin(\rho,u)-\Kin(\bar\rho,\bar u)+\int\bar\phi(T)\dd(\rho_T-\bar\rho_T)=\frac12\int_0^T\!\!\int|u-\bar u|^2\dd\rho_t\dd t-\int_0^T\!\!\int(W*\bar\rho_t)\dd(\rho_t-\bar\rho_t)\dd t .
\end{equation}

\emph{Step 3: the interaction.} By~\eqref{eq:F-expansion} with $\mu=\rho_t$ and $\rho=\bar\rho_t$, integrated in time,
\[
\int_0^T\big(F(\rho_t)-F(\bar\rho_t)\big)\dd t=\int_0^T\!\!\int(W*\bar\rho_t)\dd(\rho_t-\bar\rho_t)\dd t+\frac12\int_0^T\Qw(\rho_t-\bar\rho_t)\dd t .
\]
Adding this to~\eqref{eq:basic-step2}, the two integrals of $W*\bar\rho_t$ cancel, the left-hand side becomes $\Ecal(\rho,u)-\Ecal(\bar\rho,\bar u)+\int\bar\phi(T)\dd(\rho_T-\bar\rho_T)$, and~\eqref{eq:verif-E} follows.
\end{proof}

\begin{theorem}[Uniqueness]\label{thm:verification}
Assume \A{R}, \A{CV} and \A{K}. Let $C>0$, $\nu\in\PT$, and let $(\bar\phi,\bar\rho)$ solve~\eqref{eq:system} with $\bar\phi\in C^{1+\gamma/2,2+\gamma}$ for some $\gamma\in(0,1)$, $\bar\rho\in C([0,T];\PT)$ and $(\bar\rho,\bar u)\in\Adm$, where $\bar u=-\nabla\bar\phi$. Then for every $(\rho,u)\in\Adm$,
\begin{equation}\label{eq:verification}
J_C(\rho,u)-J_C(\bar\rho,\bar u)=\frac12\int_0^T\!\!\int_{\Td}|u-\bar u|^2\dd\rho_t\dd t+\frac12\int_0^T\Qw(\rho_t-\bar\rho_t)\dd t+C\,\Breg{\rho_T}{\bar\rho_T}.
\end{equation}
Consequently:
\begin{enumerate}[label=\textup{(\roman*)}]
\item $(\bar\rho,\bar u)$ is the unique minimizer of $J_C$ over $\Adm$, controls being identified $\rho_t\dd t$-a.e.;
\item $\bar\phi$ is the unique classical solution of the backward equation in~\eqref{eq:system} with $\rho=\bar\rho$ and terminal value $C\hnu(\bar\rho_T)$;
\item \eqref{eq:system} has exactly one solution in the class described above; it is the solution of \cref{thm:existence}, and $V_C=J_C(\rho_C,-\nabla\phi_C)$.
\end{enumerate}
\end{theorem}

\begin{proof}
\emph{The identity.} \Cref{prop:basic-identity} applies to $(\bar\phi,\bar\rho)$. Since $\bar\phi(T)=C\hnu(\bar\rho_T)$, the definition~\eqref{eq:bregman} gives
\[
\begin{aligned}
&C\big(\Sk(\rho_T,\nu)-\Sk(\bar\rho_T,\nu)\big)-\int\bar\phi(T)\dd(\rho_T-\bar\rho_T)\\
&\qquad=C\Big(\Sk(\rho_T,\nu)-\Sk(\bar\rho_T,\nu)-\int\hnu(\bar\rho_T)\dd(\rho_T-\bar\rho_T)\Big)=C\,\Breg{\rho_T}{\bar\rho_T}.
\end{aligned}
\]
Adding $C(\Sk(\rho_T,\nu)-\Sk(\bar\rho_T,\nu))$ to both sides of~\eqref{eq:verif-E} gives~\eqref{eq:verification}.

\emph{\textup{(i)}.} The three terms on the right of~\eqref{eq:verification} are nonnegative: the second by \A{CV} and \cref{lem:CV}\textup{(ii)}, the third by~\eqref{eq:bregman-nonneg}, which uses \A{K}. Hence $J_C(\rho,u)\ge J_C(\bar\rho,\bar u)$. If equality holds, then $\int_0^T\!\int|u-\bar u|^2\dd\rho_t\dd t=0$, so $u=\bar u$ $\rho_t\dd t$-a.e.\ and $\rho$ satisfies~\eqref{eq:weakFP} with the drift $\bar u=-\nabla\bar\phi\in C^{(1+\gamma)/2,1+\gamma}\subset C^{\gamma/2,\gamma}$. By \cref{lem:FP-unique}, $\rho=\bar\rho$.

\emph{\textup{(ii)}.} Let $\phi'\in C^{1,2}([0,T]\times\Td)$ solve the backward equation with source $W*\bar\rho_t$ and terminal value $C\hnu(\bar\rho_T)$. By the Hopf--Cole computation of \cref{sec:frozen}, $e^{-\phi'/(2a)}$ and $e^{-\bar\phi/(2a)}$ are bounded positive classical solutions of~\eqref{eq:frozen-linear} with $r=\bar\rho$, whose potential $W*\bar\rho_t/(2a)$ is bounded and continuous by~\eqref{eq:conv-Lip}. Both are given by the right-hand side of~\eqref{eq:FK-rep} (\app{app:frozen}), so $\phi'=\bar\phi$.

\emph{\textup{(iii)}.} If $(\phi',\rho')$ is a second solution in the class, \eqref{eq:verification} holds with $(\phi',\rho')$ as reference, so $(\rho',-\nabla\phi')$ and $(\bar\rho,\bar u)$ both minimize $J_C$; by \textup{(i)}, $\rho'=\bar\rho$, and by \textup{(ii)}, $\phi'=\bar\phi$. The solution of \cref{thm:existence} belongs to the class by its parts \textup{(i)} and \textup{(iii)}.
\end{proof}

\section{The penalization limit and empirical targets}\label{sec:limit}

We now let $C\to\infty$. The variational limit (\cref{thm:gamma}) uses the minimizers of \cref{lem:existence-any} and \A{K}, which gives the positivity and separation of $\Sk$; the convexity \A{CV} of the interaction enters through the verification identity in \cref{thm:strong}.

\subsection{Finite-energy reachability}\label{sec:reach}

\begin{assumption}\label{ass:F}
There is $(\rho,u)\in\Adm$ with $\rho_T=\nu$. Equivalently, since $|\int_0^TF(\rho_t)\dd t|\le\frac T2\|W\|_\infty$, $V_\infty<\infty$.
\end{assumption}

\begin{proposition}\label{prop:entropy}
Assume \A{R}, and let $\eta_t=\Theta_{at}*\rho_0$ be the heat flow of $\rho_0$. For every $(\rho,u)\in\Adm$ and $t\in(0,T]$,
\begin{equation}\label{eq:entropy-bound}
\KL(\rho_t\,|\,\eta_t)\le\frac1{2\sigma^2}\int_0^t\!\!\int_{\Td}|u|^2\dd\rho_s\dd s\le\frac{\Kin(\rho,u)}{\sigma^2}.
\end{equation}
Consequently, if \A{F} holds, then $\KL(\nu\,|\,\eta_T)<\infty$ and $\nu$ is absolutely continuous. If $\nu$ is not absolutely continuous, for instance an empirical measure, then \A{F} fails and $V_\infty=+\infty$.
\end{proposition}

The proof is in \app{app:entropy}; it tests~\eqref{eq:weakFP} with the logarithm of a backward heat flow and concludes with the Donsker--Varadhan formula. When the drift generates a path measure, \eqref{eq:entropy-bound} is the classical consequence of Girsanov's theorem and the data-processing inequality~\cite{DaiPra1991,Leonard2014}. Conversely, smooth strictly positive targets satisfy \A{F} (\cref{lem:approx-reach}).

\subsection{\texorpdfstring{$\Gamma$}{Gamma}-convergence and convergence of minima}\label{sec:hard-limit}

The functionals are regarded as functions of law--flux pairs, and $\Gamma$-convergence is understood sequentially in the topology $\tau$ of~\eqref{eq:tau}; see~\cite{DalMaso1993} and \cref{rem:metrizable}.

\begin{theorem}[$\Gamma$-convergence]\label{thm:gamma}
Assume \A{R} and \A{K}. Then:
\begin{enumerate}[label=\textup{(\roman*)}]
\item \emph{$\Gamma$-convergence.} For every sequence $C_n\to\infty$, $J_{C_n}$ sequentially $\Gamma$-converges to $J_\infty$ in $\tau$: $J_\infty(\rho,m)\le\liminf_nJ_{C_n}(\rho_n,m_n)$ whenever $(\rho_n,m_n)\to(\rho,m)$ in $\tau$, and every $(\rho,m)$ is the $\tau$-limit of a sequence with $\limsup_nJ_{C_n}(\rho_n,m_n)\le J_\infty(\rho,m)$.
\item \emph{Equicoercivity.} For every $M\in\R$, $\bigcup_{C>0}\{J_C\le M\}$ is relatively sequentially compact in $\tau$.
\item \emph{Values.} $C\mapsto V_C$ is nondecreasing and $V_C\uparrow V_\infty$ in $\R\cup\{+\infty\}$. In particular, $V_C\to+\infty$ if $\nu$ is not absolutely continuous.
\end{enumerate}
If, in addition, \A{F} holds, then:
\begin{enumerate}[label=\textup{(\roman*)},resume]
\item \emph{Minimizers.} $J_\infty$ attains its finite minimum $V_\infty$, and every $\tau$-cluster point of minimizers $(\rho_C,u_C\varrho_C)$ of $J_C$ as $C\to\infty$ is $(\rho,u\varrho)$ for a minimizer $(\rho,u)$ of $J_\infty$;
\item \emph{Running costs and penalty.} $\Ecal(\rho_C,u_C)\to V_\infty$ and $C\,\Sk(\rho_C(T),\nu)\to0$ for every family of minimizers $(\rho_C,u_C)$ of $J_C$.
\end{enumerate}
\end{theorem}

\begin{proof}
Put $B=\frac T2\|W\|_\infty$. Under \A{K}, $\Sk\ge0$ by \cref{prop:TKI}. Since $J_C=\Kin+\int_0^TF(\rho_t)\dd t+C\,\Sk(\rho_T,\nu)$ and $|\int_0^TF(\rho_t)\dd t|\le B$, every $(\rho,u)\in\Adm$ and $C>0$ satisfy
\begin{equation}\label{eq:K-by-J}
\Kin(\rho,u)\le J_C(\rho,u)+B,\qquad0\le C\,\Sk(\rho_T,\nu)\le J_C(\rho,u)+B .
\end{equation}

\emph{\textup{(i)}, lower bound.} Let $(\rho_n,m_n)\to(\rho,m)$ in $\tau$ and $\ell=\liminf_nJ_{C_n}(\rho_n,m_n)$. If $\ell=+\infty$ there is nothing to prove. Otherwise pass to a subsequence, not relabelled, with $J_{C_n}(\rho_n,m_n)\to\ell$ and $J_{C_n}(\rho_n,m_n)\le M:=\ell+1$. Then $m_n=u_n\varrho_n$ with $(\rho_n,u_n)\in\Adm$, and~\eqref{eq:K-by-J} gives the action bound and the vanishing of the penalty:
\begin{equation}\label{eq:gamma-bounds}
\Kin(\rho_n,u_n)\le M+B,\qquad0\le\Sk(\rho_{n,T},\nu)\le\frac{M+B}{C_n}\xrightarrow[n\to\infty]{}0 .
\end{equation}
By \cref{prop:compactness}, a further subsequence converges in $\tau$ to some $(\rho',u'\varrho')$ with $(\rho',u')\in\Adm$; since $\tau$-limits are unique, $\rho'=\rho$ and $m=u\varrho$ with $u=u'$, and~\eqref{eq:K-lsc} holds along this subsequence. Since $\Wone(\rho_{n,T},\rho_T)\to0$, \cref{lem:OT-Lipschitz} and~\eqref{eq:gamma-bounds} identify the endpoint:
\[
\Sk(\rho_T,\nu)=\lim_{n\to\infty}\Sk(\rho_{n,T},\nu)=0,\qquad\text{hence }\rho_T=\nu\text{ by \cref{prop:TKI}.}
\]
Finally, by~\eqref{eq:K-lsc}, \eqref{eq:F-Lip} and $C_n\Sk\ge0$,
\[
\begin{aligned}
J_\infty(\rho,m)=\Kin(\rho,u)+\int_0^TF(\rho_t)\dd t&\le\liminf_{n\to\infty}\Big(\Kin(\rho_n,u_n)+\int_0^TF(\rho_{n,t})\dd t\Big)\\
&\le\lim_{n\to\infty}J_{C_n}(\rho_n,m_n)=\ell .
\end{aligned}
\]

\emph{\textup{(i)}, recovery.} If $J_\infty(\rho,m)=+\infty$, the constant sequence satisfies the upper bound trivially. If $J_\infty(\rho,m)<\infty$, then $m=u\varrho$ with $(\rho,u)\in\Adm$ and $\rho_T=\nu$, and for the constant sequence
\[
J_{C_n}(\rho,m)=\Ecal(\rho,u)+C_n\,\Sk(\nu,\nu)=\Ecal(\rho,u)=J_\infty(\rho,m)\qquad\text{for every }n .
\]

\emph{\textup{(ii)}.} By~\eqref{eq:K-by-J}, for every $C>0$ the set $\{J_C\le M\}$ is contained in $\{(\rho,u\varrho):(\rho,u)\in\Adm,\ \Kin(\rho,u)\le M+B\}$, which is relatively sequentially compact in $\tau$ by \cref{prop:compactness}.

\emph{\textup{(iii)}.} Since $\Sk\ge0$, $J_C\le J_{C'}\le J_\infty$ for $C\le C'$, with $J_C=J_\infty$ on pairs with $\rho_T=\nu$. Hence $V_C$ is nondecreasing and $\ell:=\lim_{C\to\infty}V_C\le V_\infty$. Suppose $\ell<\infty$, let $C_n\to\infty$, and let $(\rho_n,u_n)$ minimize $J_{C_n}$ (\cref{lem:existence-any}), so that $J_{C_n}(\rho_n,u_n)=V_{C_n}\le\ell$. By \textup{(ii)}, a subsequence converges in $\tau$ to some $(\rho,u\varrho)$, and by the lower bound in \textup{(i)},
\begin{equation}\label{eq:gamma-limit-point}
V_\infty\le J_\infty(\rho,u)\le\liminf_{n\to\infty}V_{C_n}=\ell .
\end{equation}
Thus $\ell=V_\infty$ in all cases. If $\nu$ is not absolutely continuous, $V_\infty=+\infty$ by \cref{prop:entropy}.

\emph{\textup{(iv)}.} Under \A{F}, $V_\infty<\infty$, so the argument of \textup{(iii)} applies to every sequence $C_n\to\infty$ and every family of minimizers: every $\tau$-cluster point $(\rho,u\varrho)$ satisfies~\eqref{eq:gamma-limit-point} with $\ell=V_\infty$, that is, $J_\infty(\rho,u)=V_\infty$. Cluster points exist by \textup{(ii)}, so the minimum is attained.

\emph{\textup{(v)}.} Since $C\,\Sk\ge0$, $\Ecal(\rho_C,u_C)\le V_C\le V_\infty$. Let $C_n\to\infty$. Choose a subsequence realizing $\liminf_n\Ecal(\rho_{C_n},u_{C_n})$ and then, by \textup{(ii)}, a further subsequence converging in $\tau$ to some $(\rho,u\varrho)$; by \textup{(iv)}, $\Ecal(\rho,u)=V_\infty$. By~\eqref{eq:K-lsc} and~\eqref{eq:F-Lip}, $\Ecal$ is lower semicontinuous along this subsequence, so
\[
V_\infty=\Ecal(\rho,u)\le\liminf_{n\to\infty}\Ecal(\rho_{C_n},u_{C_n})\le\limsup_{n\to\infty}\Ecal(\rho_{C_n},u_{C_n})\le V_\infty .
\]
Hence $\Ecal(\rho_C,u_C)\to V_\infty$, and $C\,\Sk(\rho_C(T),\nu)=V_C-\Ecal(\rho_C,u_C)\to V_\infty-V_\infty=0$ by \textup{(iii)}.
\end{proof}

\begin{remark}\label{rem:general-penalty}
The proof is an instance of the penalty principle and uses $\Sk$ only through nonnegativity, continuity and separation. Let $\mathfrak D:\PT\times\PT\to[0,\infty)$ be jointly continuous for narrow convergence, with $\mathfrak D(\mu,\eta)=0$ if and only if $\mu=\eta$; for a fixed target, continuity of $\mu\mapsto\mathfrak D(\mu,\nu)$ suffices. Define $J^{\mathfrak D}_C(\rho,u)=\Ecal(\rho,u)+C\,\mathfrak D(\rho_T,\nu)$ on $\Adm$ and $+\infty$ outside. Under \A{R}, $J^{\mathfrak D}_C$ has a minimizer by the proof of \cref{lem:existence-any}, and parts \textup{(i)--(iii)} of \cref{thm:gamma} hold for $J^{\mathfrak D}_C$; under \A{F}, so do \textup{(iv)} and \textup{(v)}, in the form $\Ecal(\rho_C,u_C)\to V_\infty$ and $C\,\mathfrak D(\rho_C(T),\nu)\to0$. Indeed, if $J^{\mathfrak D}_{C_n}(\rho_n,u_n)\le M$ and $B=\frac T2\|W\|_\infty$, then
\[
\Kin(\rho_n,u_n)\le M+B,\qquad0\le\mathfrak D(\rho_n(T),\nu)\le\frac{M+B}{C_n}\xrightarrow[n\to\infty]{}0 ,
\]
so along a $\tau$-convergent subsequence (\cref{prop:compactness}) continuity gives $\mathfrak D(\rho(T),\nu)=0$, hence $\rho(T)=\nu$. The lower bound then follows from~\eqref{eq:K-lsc} and~\eqref{eq:F-Lip}, and the constant sequence at a pair with $\rho_T=\nu$ is a recovery sequence, the upper bound being trivial where $J_\infty=+\infty$. Parts \textup{(ii)--(v)} follow as above. No triangle inequality is involved. The classical solutions of \cref{thm:existence}, the uniqueness of \cref{thm:verification} and the rates of \cref{sec:rates} depend on the first variation and on the kernel structure of $\Sk$.
\end{remark}

\subsection{Strong convergence of feedbacks}\label{sec:strong}

\begin{theorem}\label{thm:strong}
Assume \A{R}, \A{CV}, \A{K} and \A{F}. For $C>0$ let $(\rho_C,u_C)$, with $u_C=-\nabla\phi_C$, be the unique minimizer of $J_C$ (\cref{thm:existence,thm:verification}). Then for every minimizer $(\rho^*,u^*)$ of $J_\infty$,
\begin{equation}\label{eq:strong}
\int_0^T\!\!\int_{\Td}|u_C-u^*|^2\dd\rho^*_t\dd t+\int_0^T\Qw(\rho_{C,t}-\rho^*_t)\dd t\le2\,(V_\infty-V_C)\longrightarrow0\qquad(C\to\infty).
\end{equation}
Both terms on the left are nonnegative; in particular $u_C\to u^*$ in $L^2(\rho^*_t\dd t)$.
\end{theorem}

\begin{proof}
Apply~\eqref{eq:verification} with reference $(\bar\rho,\bar u)=(\rho_C,u_C)$ and competitor $(\rho,u)=(\rho^*,u^*)$:
\[
J_C(\rho^*,u^*)-J_C(\rho_C,u_C)=\frac12\int_0^T\!\!\int|u^*-u_C|^2\dd\rho^*_t\dd t+\frac12\int_0^T\Qw(\rho^*_t-\rho_{C,t})\dd t+C\,\Breg{\rho^*_T}{\rho_C(T)}.
\]
Since $\rho^*_T=\nu$ and $\Sk(\nu,\nu)=0$, $J_C(\rho^*,u^*)=\Ecal(\rho^*,u^*)=J_\infty(\rho^*,u^*)=V_\infty$, while $J_C(\rho_C,u_C)=V_C$. As $\Qw$ is even and $\Breg{\nu}{\rho_C(T)}\ge0$ by~\eqref{eq:bregman-nonneg},
\[
\int_0^T\!\!\int|u_C-u^*|^2\dd\rho^*_t\dd t+\int_0^T\Qw(\rho_{C,t}-\rho^*_t)\dd t=2(V_\infty-V_C)-2C\,\Breg{\nu}{\rho_C(T)}\le2(V_\infty-V_C).
\]
Both terms on the left are nonnegative, the second by \A{CV} and \cref{lem:CV}, and $V_\infty-V_C\to0$ by \cref{thm:gamma}\textup{(iii)}, since $V_\infty<\infty$ under \A{F}.
\end{proof}

The estimate holds for every minimizer $(\rho^*,u^*)$ of $J_\infty$, and the error is weighted by the law $\rho^*_t\dd t$ of that minimizer.

\subsection{Empirical targets}\label{sec:empirical}

Let $Y_1,Y_2,\dots$ be independent with law $\nu\in\PT$ on a probability space $(\Omega,\mathfrak F,\Pb)$, and let $\nu_N=\frac1N\sum_{j\le N}\delta_{Y_j}$. Denote by $\Jemp$ the functional $J_C$ with $\nu$ replaced by $\nu_N$, and by $V_{C,N}$ its infimum. For $\delta\ge0$, a \emph{$\delta$-minimizer} of $\Jemp$ is an admissible pair $(\tilde\rho,\tilde u)$ with $\Jemp(\tilde\rho,\tilde u)\le V_{C,N}+\delta$. Exact minimizers exist by \cref{lem:existence-any}; under \A{CV} and \A{K} the exact minimizer is unique and given by \cref{thm:existence,thm:verification} with $\nu_N$ in place of $\nu$. Under \A{K}, $V_{C,N}\to\infty$ as $C\to\infty$ with $N$ fixed (\cref{thm:gamma}\textup{(iii)}), so the relevant comparison is with the population law. Define the modulus
\begin{equation}\label{eq:modulus}
\Omega_\eps(s)=\sup\big\{\Wtwo(\alpha,\beta):\ \alpha,\beta\in\PT,\ \Sk(\alpha,\beta)\le s\big\},\qquad s\ge0 .
\end{equation}
It is nondecreasing, takes values in $[0,D]$, depends only on $c$ and $\eps$, and $\Wtwo(\alpha,\beta)\le\Omega_\eps(\Sk(\alpha,\beta))$.

\begin{lemma}\label{lem:approx-reach}
Assume \A{R}, and let $\nu'\in\PT$ have a density in $C^\infty(\Td)$ that is strictly positive. Then there is $(\rho',u')\in\Adm$ with $\rho'_T=\nu'$ and $u'$ bounded. In particular \A{F} holds for $\nu'$.
\end{lemma}

\begin{proof}
On $[0,T/2]$ take the heat-flow pair $(\eta,0)$ of \cref{sec:admissible}. The density $\eta_{T/2}=\Theta_{aT/2}*\rho_0$ is smooth, and $\eta_{T/2}\ge\min\Theta_{aT/2}>0$ because $\rho_0$ is a probability density. On $[T/2,T]$ let $\theta(t)=(2t-T)/T$ and
\[
\begin{gathered}
r_t=(1-\theta(t))\,\eta_{T/2}+\theta(t)\,\nu',\qquad r_{T/2}=\eta_{T/2},\qquad r_T=\nu',\\
\int r_t\dd x=1,\qquad r_t\ge m_r:=\min\{\min\eta_{T/2},\min\nu'\}>0 .
\end{gathered}
\]
Since $\nu'-\eta_{T/2}$ is smooth with zero mean, there is a smooth $\psi$ with $\Delta\psi=\nu'-\eta_{T/2}$, namely $\hat\psi(n)=-(\widehat{\nu'}(n)-\hat\eta_{T/2}(n))/(4\pi^2|n|^2)$ for $n\ne0$ and $\hat\psi(0)=0$. Put
\[
u'_t=\frac{\nabla q_t}{r_t},\qquad q_t=a\,r_t-\frac2T\,\psi,\qquad t\in[T/2,T].
\]
Since $\partial_tr_t=\frac2T(\nu'-\eta_{T/2})=\frac2T\Delta\psi$,
\[
\dvg(r_tu'_t)=\Delta q_t=a\Delta r_t-\partial_tr_t,\qquad\text{that is,}\qquad\partial_tr-a\Delta r+\dvg(ru')=0\ \text{ on }[T/2,T]\times\Td ,
\]
classically, and $\|u'\|_\infty\le(a\|\nabla r\|_\infty+\frac2T\|\nabla\psi\|_\infty)/m_r$. For $\zeta\in C^{1,2}$ and $s\in[T/2,t]$, integration by parts on $\Td$ gives
\[
\frac{\ds}{\ds s}\int\zeta(s)r_s\dd x=\int\Big(\partial_s\zeta\,r_s+\zeta\big(a\Delta r_s-\dvg(r_su'_s)\big)\Big)\dd x=\int\big(\partial_s\zeta+a\Delta\zeta+u'_s\cdot\nabla\zeta\big)r_s\dd x,
\]
and integration over $[T/2,t]$ gives~\eqref{eq:weakFP} on $[T/2,t]$. Let $\rho'=\eta$, $u'=0$ on $[0,T/2)$ and $\rho'=r$ on $[T/2,T]$. The curve $\rho'$ is narrowly continuous, $u'$ is bounded and Borel, and for $t>T/2$ identity~\eqref{eq:weakFP} on $[0,t]$ is the sum of the identities on $[0,T/2]$ and $[T/2,t]$. Hence $(\rho',u')\in\Adm$ and $\rho'_T=\nu'$.
\end{proof}

\begin{theorem}\label{thm:empirical}
Assume \A{R} and \A{K}, and let $\nu\in\PT$ be arbitrary.
\begin{enumerate}[label=\textup{(\roman*)}]
\item Let $(\rho',u')\in\Adm$, $\nu'=\rho'_T$ and $\Lambda'=\Ecal(\rho',u')+\frac T2\|W\|_\infty\ge0$. For every $N\ge1$, $C>0$, $\delta\ge0$, every realization of the sample and every $\delta$-minimizer $(\tilde\rho,\tilde u)$ of $\Jemp$,
\begin{align}
\Sk\big(\tilde\rho(T),\nu_N\big)&\le\Sk(\nu',\nu_N)+\frac{\Lambda'+\delta}{C},\label{eq:emp-Sk}\\
\Wtwo\big(\tilde\rho(T),\nu\big)&\le\Wtwo(\nu_N,\nu)+\Omega_\eps\Big(\Sk(\nu',\nu_N)+\frac{\Lambda'+\delta}{C}\Big).\label{eq:emp-W2}
\end{align}
If \A{F} holds for $\nu$, one may take $\nu'=\nu$.
\item $\Omega_\eps(s)\to0$ as $s\downarrow0$.
\item Let $C_N\to\infty$ be deterministic and $\delta_N\ge0$ with $\delta_N/C_N\to0$. On the event $\{\nu_N\to\nu\text{ narrowly}\}$, which has probability one, every choice of $\delta_N$-minimizers $(\tilde\rho_N,\tilde u_N)$ of $J_{C_N,N}$ satisfies
\begin{equation}\label{eq:emp-consistency}
\Sk\big(\tilde\rho_N(T),\nu_N\big)\to0\qquad\text{and}\qquad\Wtwo\big(\tilde\rho_N(T),\nu\big)\to0 .
\end{equation}
\end{enumerate}
\end{theorem}

\begin{proof}
\emph{\textup{(i)}.} Admissibility does not involve the target, so $(\rho',u')$ is a competitor for $\Jemp$. With $\Jemp(\tilde\rho,\tilde u)\le V_{C,N}+\delta$ and~\eqref{eq:E-lower},
\[
-\frac T2\|W\|_\infty+C\,\Sk(\tilde\rho(T),\nu_N)\le\Ecal(\tilde\rho,\tilde u)+C\,\Sk(\tilde\rho(T),\nu_N)\le V_{C,N}+\delta\le\Ecal(\rho',u')+C\,\Sk(\nu',\nu_N)+\delta .
\]
Dividing by $C$ gives~\eqref{eq:emp-Sk}. By the triangle inequality for $\Wtwo$, the definition of $\Omega_\eps$ and its monotonicity,
\[
\Wtwo(\tilde\rho(T),\nu)\le\Wtwo(\nu_N,\nu)+\Wtwo(\tilde\rho(T),\nu_N)\le\Wtwo(\nu_N,\nu)+\Omega_\eps\big(\Sk(\tilde\rho(T),\nu_N)\big),
\]
and~\eqref{eq:emp-W2} follows from~\eqref{eq:emp-Sk}.

\emph{\textup{(ii)}.} The limit $\delta_0=\lim_{s\downarrow0}\Omega_\eps(s)$ exists by monotonicity. If $\delta_0>0$, there are $\alpha_j,\beta_j\in\PT$ with $\Sk(\alpha_j,\beta_j)\le1/j$ and $\Wtwo(\alpha_j,\beta_j)\ge\delta_0/2$. By compactness of $\PT$, along a subsequence $\alpha_j\to\alpha$ and $\beta_j\to\beta$ narrowly, hence in $\Wtwo$, so $\Wtwo(\alpha,\beta)\ge\delta_0/2$. By \cref{lem:OT-Lipschitz,prop:TKI}, $0\le\Sk(\alpha,\beta)=\lim_j\Sk(\alpha_j,\beta_j)=0$, so $\alpha=\beta$, a contradiction.

\emph{\textup{(iii)}.} By Varadarajan's theorem~\cite[Theorem~11.4.1]{Dudley2002}, $\{\nu_N\to\nu\text{ narrowly}\}$ has probability one. Fix a realization in this event and fix $s>0$. The density of $\nu^s=\Theta_s*\nu$ is smooth and at least $\min\Theta_s>0$, so \cref{lem:approx-reach} gives $(\rho^s,u^s)\in\Adm$ with $\rho^s_T=\nu^s$ and $\Lambda^s=\Ecal(\rho^s,u^s)+\frac T2\|W\|_\infty<\infty$, independent of $N$. By~\eqref{eq:emp-Sk} with $(\rho',u')=(\rho^s,u^s)$, \cref{lem:OT-Lipschitz}, $C_N\to\infty$ and $\delta_N/C_N\to0$, for this fixed $s$,
\begin{equation}\label{eq:emp-limsup}
\limsup_{N\to\infty}\Sk(\tilde\rho_N(T),\nu_N)\le\lim_{N\to\infty}\Big(\Sk(\nu^s,\nu_N)+\frac{\Lambda^s}{C_N}+\frac{\delta_N}{C_N}\Big)=\Sk(\nu^s,\nu).
\end{equation}
The limit $N\to\infty$ is taken at fixed $s$ because $\Lambda^s$ may be unbounded as $s\downarrow0$. The left-hand side of~\eqref{eq:emp-limsup} does not depend on $s$. Letting now $s\downarrow0$, $\nu^s\to\nu$ narrowly, so $\Sk(\nu^s,\nu)\to\Sk(\nu,\nu)=0$ by \cref{lem:OT-Lipschitz}. Since $\Sk\ge0$, this proves the first limit in~\eqref{eq:emp-consistency}. The second follows from
\[
\Wtwo(\tilde\rho_N(T),\nu)\le\Wtwo(\nu_N,\nu)+\Omega_\eps\big(\Sk(\tilde\rho_N(T),\nu_N)\big)\xrightarrow[N\to\infty]{}0 ,
\]
by \textup{(ii)} and because $\Wtwo$ metrizes narrow convergence on $\Td$.
\end{proof}

\begin{remark}\label{rem:empirical-scope}
The hypotheses of \cref{thm:empirical}\textup{(iii)} on the pairs $(\tilde\rho_N,\tilde u_N)$ are exact admissibility, $C_N\to\infty$, and
\[
0\le J_{C_N,N}(\tilde\rho_N,\tilde u_N)-V_{C_N,N}\le\delta_N,\qquad\delta_N\ge0,\qquad\frac{\delta_N}{C_N}\to0 .
\]
The objective gap need only be bounded by $\delta_N$, and any analytic bound suffices. For a numerical method that returns exactly admissible pairs, the terminal laws are therefore consistent as soon as the optimization error is $o(C_N)$.
\end{remark}

\section{Convergence rates}\label{sec:rates}

\Cref{thm:strong} reduces the convergence of feedbacks to that of values. This section bounds the distance between the penalized minimizer $(\rho_C,u_C)$ and a planning solution under two additional hypotheses: classical solvability of the planning system, \A{M}, and a source condition on its terminal multiplier, \A{SRC}. Throughout, $\eps>0$ is fixed.

\subsection{The terminal multiplier}\label{sec:multiplier}

\begin{assumption}\label{ass:M}
There are $\gamma\in(0,1)$, $\phi^*\in C^{1+\gamma/2,2+\gamma}([0,T]\times\Td)$ and $\rho^*\in C([0,T];\PT)$ such that $(\rho^*,-\nabla\phi^*)\in\Adm$ and
\begin{equation}\label{eq:planning}
\left\{
\begin{aligned}
&-\partial_t\phi^*-a\Delta\phi^*+\tfrac12|\nabla\phi^*|^2=W*\rho^*_t &&\text{in }(0,T)\times\Td,\\
&\partial_t\rho^*-a\Delta\rho^*-\dvg(\rho^*\nabla\phi^*)=0 &&\text{in }(0,T)\times\Td,\\
&\rho^*(0)=\rho_0,\qquad\rho^*(T)=\nu, &&
\end{aligned}
\right.
\end{equation}
the first equation classically and the second in the sense of \cref{def:adm}. We put $u^*=-\nabla\phi^*$ and call $\lambda=\phi^*(T)\in C^{2+\gamma}(\Td)$ the \emph{terminal multiplier}.
\end{assumption}

\begin{remark}\label{rem:M}
Since $\Kin(\rho^*,u^*)\le\frac T2\|\nabla\phi^*\|_\infty^2<\infty$, \A{M} implies \A{F} and, by~\eqref{eq:entropy-bound}, $\KL(\nu\,|\,\eta_T)<\infty$. The density argument in the proof of \cref{thm:existence}\textup{(iv)} (\app{app:existence}) uses only $\phi_C\in C^{1+\gamma/2,2+\gamma}$ and admissibility, so it applies to $(\phi^*,\rho^*)$: under \A{M}, $\nu$ admits a continuous, strictly positive density. Densities being defined almost everywhere, this is a statement about the existence of such a representative: \A{M} excludes every target none of whose density representatives is continuous and strictly positive. Two cases are distinct. A target that is not absolutely continuous has $\KL(\nu\,|\,\eta_T)=+\infty$, because $\eta_T$ has the strictly positive density $\Theta_{aT}*\rho_0$, and already violates \A{F}. A target with finite relative entropy can still violate \A{M}, for instance when its density is continuous and vanishes at some point, or has no continuous representative. The system~\eqref{eq:planning} is invariant under $\phi^*\mapsto\phi^*+s$, $s\in\R$, so the terminal multiplier is determined up to an additive constant, and \A{M} holds for $\lambda+s$ whenever it holds for $\lambda$.
\end{remark}

\begin{lemma}\label{lem:hard-identity}
Assume \A{R} and \A{M}. For every $(\rho,u)\in\Adm$,
\begin{equation}\label{eq:hard-identity}
\Ecal(\rho,u)+\int_{\Td}\lambda\dd(\rho_T-\nu)-\Ecal(\rho^*,u^*)=\frac12\int_0^T\!\!\int_{\Td}|u-u^*|^2\dd\rho_t\dd t+\frac12\int_0^T\Qw(\rho_t-\rho^*_t)\dd t .
\end{equation}
If, in addition, \A{CV} holds, then $(\rho^*,u^*)$ minimizes $\Ecal$ among admissible pairs with $\rho_T=\nu$, and $\Ecal(\rho^*,u^*)=V_\infty$.
\end{lemma}

\begin{proof}
The pair $(\bar\phi,\bar\rho)=(\phi^*,\rho^*)$ satisfies the hypotheses of \cref{prop:basic-identity}, and~\eqref{eq:verif-E} with $\bar\phi(T)=\lambda$ and $\bar\rho_T=\nu$ is~\eqref{eq:hard-identity}. If $\rho_T=\nu$, the pairing vanishes and, under \A{CV}, the right-hand side is nonnegative by \cref{lem:CV}, so $\Ecal(\rho,u)\ge\Ecal(\rho^*,u^*)$. Since $(\rho^*,u^*)$ is admissible with $\rho^*_T=\nu$, $\Ecal(\rho^*,u^*)=V_\infty$.
\end{proof}

\subsection{Comparison of the penalized and constrained controls}\label{sec:comparison}

\begin{proposition}\label{prop:comparison}
Assume \A{R}, \A{CV}, \A{K} and \A{M}, and let $(\rho_C,u_C)$ be the minimizer of $J_C$. Then for every $C>0$,
\begin{equation}\label{eq:comparison}
\begin{aligned}
&\frac12\int_0^T\!\!\int_{\Td}|u_C-u^*|^2\dd(\rho_{C,t}+\rho^*_t)\dd t+\int_0^T\Qw(\rho_{C,t}-\rho^*_t)\dd t\\
&\qquad=\int_{\Td}\big[\lambda-C\,\hnu(\rho_C(T))\big]\dd(\rho_C(T)-\nu),
\end{aligned}
\end{equation}
and
\begin{equation}\label{eq:h-pairing-lower}
\begin{aligned}
\int_{\Td}\hnu(\rho_C(T))\dd(\rho_C(T)-\nu)&=\Sk(\rho_C(T),\nu)+\Breg{\nu}{\rho_C(T)}\\
&\ge\Sk(\rho_C(T),\nu)\ge\frac\eps2\big\|\beta_{\rho_C(T)}-\beta_\nu\big\|^2_{\Hsd}.
\end{aligned}
\end{equation}
\end{proposition}

\begin{proof}
By \cref{lem:hard-identity}, $J_C(\rho^*,u^*)=\Ecal(\rho^*,u^*)=V_\infty$, and $J_C(\rho_C,u_C)=V_C$ by \cref{thm:verification}.

\emph{Penalized problem, competitor $(\rho^*,u^*)$.} Identity~\eqref{eq:verification} with reference $(\rho_C,u_C)$ and competitor $(\rho^*,u^*)$, whose error is weighted by $\rho^*$, reads, since $\rho^*_T=\nu$,
\begin{equation}\label{eq:comp-penalized}
V_\infty-V_C=\frac12\int_0^T\!\!\int|u^*-u_C|^2\dd\rho^*_t\dd t+\frac12\int_0^T\Qw(\rho^*_t-\rho_{C,t})\dd t+C\,\Breg{\nu}{\rho_C(T)} .
\end{equation}

\emph{Hard problem, competitor $(\rho_C,u_C)$.} Identity~\eqref{eq:hard-identity} with $(\rho,u)=(\rho_C,u_C)$, whose error is weighted by $\rho_C$, and $\Ecal(\rho_C,u_C)=V_C-C\,\Sk(\rho_C(T),\nu)$ give
\begin{equation}\label{eq:comp-hard}
\begin{aligned}
V_C-V_\infty&=C\,\Sk(\rho_C(T),\nu)-\int\lambda\dd(\rho_C(T)-\nu)\\
&\quad+\frac12\int_0^T\!\!\int|u_C-u^*|^2\dd\rho_{C,t}\dd t+\frac12\int_0^T\Qw(\rho_{C,t}-\rho^*_t)\dd t .
\end{aligned}
\end{equation}

\emph{Sum.} Add~\eqref{eq:comp-penalized} and~\eqref{eq:comp-hard}. The left-hand sides cancel; the two kinetic terms, each with the factor $\frac12$, combine into one integral against $\rho_{C,t}+\rho^*_t$; and, $\Qw$ being even, the two interaction terms add up to $\int_0^T\Qw(\rho_{C,t}-\rho^*_t)\dd t$ with the factor $1$. Hence
\[
\begin{aligned}
&\frac12\int_0^T\!\!\int|u_C-u^*|^2\dd(\rho_{C,t}+\rho^*_t)\dd t+\int_0^T\Qw(\rho_{C,t}-\rho^*_t)\dd t\\
&\qquad=\int\lambda\dd(\rho_C(T)-\nu)-C\big[\Sk(\rho_C(T),\nu)+\Breg{\nu}{\rho_C(T)}\big].
\end{aligned}
\]

\emph{The bracket.} By~\eqref{eq:bregman} with $\mu=\nu$ and $\bar\rho=\rho_C(T)$, and $\Sk(\nu,\nu)=0$,
\[
\begin{aligned}
\Breg{\nu}{\rho_C(T)}&=\Sk(\nu,\nu)-\Sk(\rho_C(T),\nu)-\int\hnu(\rho_C(T))\dd(\nu-\rho_C(T))\\
&=-\Sk(\rho_C(T),\nu)+\int\hnu(\rho_C(T))\dd(\rho_C(T)-\nu),
\end{aligned}
\]
which is the identity in~\eqref{eq:h-pairing-lower}; inserting it in the previous display gives~\eqref{eq:comparison}. The two inequalities in~\eqref{eq:h-pairing-lower} are~\eqref{eq:bregman-nonneg} and~\eqref{eq:TKI}.
\end{proof}

\subsection{The source condition}\label{sec:SRC}

\begin{assumption}\label{ass:SRC}
The terminal multiplier $\lambda$ of \A{M} satisfies
\begin{equation}\label{eq:SRC}
\lambda\,\omega_\nu\in\Hs,\qquad\omega_\nu=e^{-p_\nu/\eps}.
\end{equation}
\end{assumption}

The condition bears on the product $\lambda\,\omega_\nu$, not on $\lambda$ alone, and it is an additional hypothesis: \A{M} does not imply it. Since $\omega_\nu=\Kop\beta_\nu\in\Hs$, \eqref{eq:SRC} does not depend on the additive constant in $\lambda$. It plays the role of the source condition~\cite[(2.2)]{BurgerOsher2004} in variational regularization, where a penalty $\frac\lambda2\|Ku-f\|^2$ and a multiplier of the form $K^*w$ give a Bregman error at most $\|w\|^2/(2\lambda)$~\cite[Theorem~1]{BurgerOsher2004}. Here $\|K\cdot\|$ is replaced by $\mu\mapsto\|\beta_\mu-\beta_\nu\|_{\Hsd}$ through \cref{prop:TKI}, and the adjoint relation by the following lemma, a consequence of the reconstruction formula $\mu=\omega_\mu\beta_\mu$.

\begin{lemma}\label{lem:pairing}
Assume \A{R} and \A{K}, and let $\mu,\eta\in\PT$. If $\psi\in C(\Td)$ satisfies $\psi\,\omega_\eta\in\Hs$, then
\begin{equation}\label{eq:pairing}
\Big|\int\psi\dd(\mu-\eta)\Big|\le\Big(\|\psi\,\omega_\eta\|_{\Hs}+\|\psi\|_\infty\Big)\,\|\beta_\mu-\beta_\eta\|_{\Hsd}.
\end{equation}
\end{lemma}

\begin{proof}
Put $\delta\beta=\beta_\mu-\beta_\eta$. By~\eqref{eq:transformed}, $\Kop\delta\beta=\omega_\mu-\omega_\eta$, $\mu=\omega_\mu\beta_\mu$ and $\eta=\omega_\eta\beta_\eta$, so
\begin{equation}\label{eq:reconstruction}
\omega_\eta\,\delta\beta+(\Kop\delta\beta)\,\beta_\mu=\big(\omega_\eta\beta_\mu-\omega_\eta\beta_\eta\big)+\big(\omega_\mu\beta_\mu-\omega_\eta\beta_\mu\big)=\omega_\mu\beta_\mu-\omega_\eta\beta_\eta=\mu-\eta .
\end{equation}
Integrating $\psi$ against~\eqref{eq:reconstruction}, and using Fubini's theorem and the symmetry of $k$ in the second term,
\[
\int\psi\dd(\mu-\eta)=\int\psi\,\omega_\eta\dd\delta\beta+\iint k(x,y)\,\psi(x)\dd\beta_\mu(x)\dd\delta\beta(y)=\int\psi\,\omega_\eta\dd\delta\beta+\langle\psi\beta_\mu,\delta\beta\rangle_{\Hsd}.
\]
By~\eqref{eq:H-pairing} and the Cauchy--Schwarz inequality for $\langle\cdot,\cdot\rangle_{\Hsd}$,
\[
\Big|\int\psi\,\omega_\eta\dd\delta\beta\Big|\le\|\psi\omega_\eta\|_{\Hs}\|\delta\beta\|_{\Hsd},\qquad\big|\langle\psi\beta_\mu,\delta\beta\rangle_{\Hsd}\big|\le\|\psi\beta_\mu\|_{\Hsd}\|\delta\beta\|_{\Hsd}.
\]
Finally, since $k>0$ pointwise, $\beta_\mu\ge0$ and $\|\beta_\mu\|_{\Hsd}=1$,
\[
\|\psi\beta_\mu\|^2_{\Hsd}=\iint k(x,y)\psi(x)\psi(y)\dd\beta_\mu(x)\dd\beta_\mu(y)\le\|\psi\|_\infty^2\iint k\dd\beta_\mu\dd\beta_\mu=\|\psi\|_\infty^2 .\qedhere
\]
\end{proof}

\subsection{Convergence rates}\label{sec:rates-thm}

\begin{theorem}[Convergence rates]\label{thm:rates}
Assume \A{R}, \A{CV}, \A{K}, \A{M} and \A{SRC}. For $C>0$ let $(\rho_C,u_C)$ be the unique minimizer of $J_C$ (\cref{thm:existence,thm:verification}), and put
\begin{equation}\label{eq:A}
L_\lambda=\|\lambda\,\omega_\nu\|_{\Hs}+\|\lambda\|_\infty,\qquad A=\frac{2L_\lambda^2}{\eps}.
\end{equation}
Then for every $C>0$,
\begin{align}
\int_0^T\!\!\int_{\Td}|u_C-u^*|^2\dd(\rho_{C,t}+\rho^*_t)\dd t&\le\frac A{2C},\label{eq:rate-control}\\
\Sk(\rho_C(T),\nu)&\le\frac A{C^2},\label{eq:rate-terminal}\\
0\le V_\infty-V_C&\le\frac A{4C}.\label{eq:rate-value}
\end{align}
\end{theorem}

Estimate~\eqref{eq:rate-control} bounds the square of the error: $\|u_C-u^*\|_{L^2((\rho_{C,t}+\rho^*_t)\dd t)}\le(A/(2C))^{1/2}=O(C^{-1/2})$.

\begin{proof}
Put $x_C=\|\beta_{\rho_C(T)}-\beta_\nu\|_{\Hsd}$, and let $\mathcal E_C$ be the left-hand side of~\eqref{eq:comparison}; $\mathcal E_C\ge0$ by \A{CV}. By \A{SRC} and \cref{lem:pairing} with $\psi=\lambda$, $\mu=\rho_C(T)$ and $\eta=\nu$,
\begin{equation}\label{eq:rate-pairing}
\Big|\int\lambda\dd(\rho_C(T)-\nu)\Big|\le L_\lambda x_C .
\end{equation}
By~\eqref{eq:comparison}, the identity in~\eqref{eq:h-pairing-lower}, $\Breg{\nu}{\rho_C(T)}\ge0$ and~\eqref{eq:rate-pairing},
\begin{equation}\label{eq:rate-basic}
\mathcal E_C+C\,\Sk(\rho_C(T),\nu)=\int\lambda\dd(\rho_C(T)-\nu)-C\,\Breg{\nu}{\rho_C(T)}\le L_\lambda x_C .
\end{equation}

\emph{Controls.} By~\eqref{eq:TKI}, $C\,\Sk(\rho_C(T),\nu)\ge\frac{\eps C}2x_C^2$. Inserting this in~\eqref{eq:rate-basic} and completing the square,
\begin{equation}\label{eq:rate-quadratic}
\mathcal E_C\le L_\lambda x_C-\frac{\eps C}{2}x_C^2=\frac{L_\lambda^2}{2\eps C}-\frac{\eps C}2\Big(x_C-\frac{L_\lambda}{\eps C}\Big)^2\le\frac{L_\lambda^2}{2\eps C}=\frac A{4C}.
\end{equation}
Since $\Qw\ge0$ under \A{CV}, $\frac12\int_0^T\!\int|u_C-u^*|^2\dd(\rho_{C,t}+\rho^*_t)\dd t\le\mathcal E_C\le A/(4C)$, which is~\eqref{eq:rate-control}.

\emph{Terminal law.} Dropping $\mathcal E_C\ge0$ in~\eqref{eq:rate-basic} and using~\eqref{eq:TKI} again,
\begin{equation}\label{eq:rate-terminal-chain}
\frac{\eps C}2x_C^2\le C\,\Sk(\rho_C(T),\nu)\le L_\lambda x_C,\quad\text{so}\quad x_C\le\frac{2L_\lambda}{\eps C},\quad\Sk(\rho_C(T),\nu)\le\frac{L_\lambda x_C}{C}\le\frac{2L_\lambda^2}{\eps C^2}=\frac A{C^2} .
\end{equation}

\emph{Values.} Since $\rho^*_T=\nu$, $V_C\le J_C(\rho^*,u^*)=V_\infty$. By~\eqref{eq:hard-identity} with $(\rho,u)=(\rho_C,u_C)$, whose right-hand side is nonnegative under \A{CV}, $V_\infty=\Ecal(\rho^*,u^*)\le\Ecal(\rho_C,u_C)+\int\lambda\dd(\rho_C(T)-\nu)$. Subtracting $V_C=\Ecal(\rho_C,u_C)+C\,\Sk(\rho_C(T),\nu)$ and using~\eqref{eq:rate-pairing}, \eqref{eq:TKI} and~\eqref{eq:rate-quadratic},
\[
V_\infty-V_C\le\int\lambda\dd(\rho_C(T)-\nu)-C\,\Sk(\rho_C(T),\nu)\le L_\lambda x_C-\frac{\eps C}2x_C^2\le\frac A{4C}.\qedhere
\]
\end{proof}

\begin{remark}\label{rem:rates}
The proof also gives
\[
C\,\Sk(\rho_C(T),\nu)\le\frac AC,\qquad\int_0^T\Qw(\rho_{C,t}-\rho^*_t)\dd t\le\frac A{4C},\qquad\big\|\beta_{\rho_C(T)}-\beta_\nu\big\|_{\Hsd}\le\frac{2L_\lambda}{\eps C} .
\]
Since $(\phi^*+s,\rho^*)$ satisfies \A{M} and \A{SRC} with the multiplier $\lambda+s$, the constant $A$ may be replaced by $\inf_{s\in\R}2L_{\lambda+s}^2/\eps$. All constants are those of the fixed $\eps$, on which they depend through $\omega_\nu$ and $\Hs$. The bounds can be far from attained: for $W=0$ and $\nu=\eta_T$, the endpoint of the heat flow, \A{M} and \A{SRC} hold with $\phi^*\equiv0$ and $\lambda=0$, and $J_C\ge0=J_C(\eta,0)$ gives $u_C=u^*=0$, so the three left-hand sides of~\eqref{eq:rate-control}--\eqref{eq:rate-value} vanish. Hence no positive lower bound of order $C^{-1}$ can hold for all data; this example does not decide whether the orders are attained for other data.
\end{remark}

\section{Concluding remarks}\label{sec:conclusion}

We have studied mean-field control on the torus with quadratic control energy, a nonlocal interaction and a Sinkhorn terminal penalty at fixed entropic parameter. At every penalty level and for every target, the optimality system has a solution and the penalized functional has a minimizer; when the Gibbs kernel is positive semidefinite with a dense reproducing kernel Hilbert space and the interaction is convex, an exact verification identity makes the solution the unique minimizer. As $C\to\infty$ the penalized problems $\Gamma$-converge to the planning problem and the values increase to the constrained value; for reachable targets and convex interactions, the feedbacks converge in $L^2$ weighted by the law of any constrained minimizer. Empirical targets are never reachable, but the terminal laws of exact or approximate empirical-target minimizers converge to an arbitrary population law along every deterministic penalty sequence $C_N\to\infty$, provided the optimization gap $\delta_N\ge0$ satisfies $\delta_N/C_N\to0$. Under \A{M} and \A{SRC}, and at fixed $\eps$, \cref{thm:rates} bounds the squared weighted feedback error by $A/(2C)$, the terminal divergence by $A/C^2$ and the value gap by $A/(4C)$.

Several questions remain open: rates under weaker regularity of the multiplier, for instance by interpolation between the dual norm of $\Hs$ and weaker norms; rates for empirical targets, which require a quantitative modulus $\Omega_\eps$ together with bounds on the cost of reaching smoothed targets, on the sampling error and on the optimization error; a verification of \A{M} and \A{SRC} for given targets; estimates uniform as $\eps\downarrow0$; and extensions to non-compact state spaces.

\appendix
\section{Schr\"odinger potentials}\label{app:potentials}

Throughout, \A{R} holds and $A_c=2\Lc e^{2\Dc/\eps}$. We use that $c(\cdot,y)$ and $c(x,\cdot)$ are $\Lc$-Lipschitz, so that $|c(x,y)-c(x',y)|\le\Lc\,d(x,x')\le\Dc$ and $\osc(c(x,\cdot))\le\Dc$.

\subsection{Proof of \texorpdfstring{\cref{lem:soft}}{the soft-transform lemma}}\label{app:soft-proof}

\emph{Contraction.} For nonzero elements $\varphi_1,\varphi_2$ of a cone of nonnegative functions or measures, let $M(\varphi_1/\varphi_2)=\inf\{t>0:\varphi_1\le t\varphi_2\}$ and let $d_H(\varphi_1,\varphi_2)=\log M(\varphi_1/\varphi_2)+\log M(\varphi_2/\varphi_1)$ be Hilbert's projective metric. For positive continuous functions, $d_H(\varphi_1,\varphi_2)=\osc(\log\varphi_1-\log\varphi_2)$. By~\eqref{eq:soft-transform}, $e^{-T_\eta g/\eps}=\Kop(e^{g/\eps}\eta)$, and $e^{g/\eps}\eta\le e^{\sup(g-g')/\eps}e^{g'/\eps}\eta$, so
\begin{equation}\label{eq:A-dH}
d_H\big(\Kop(e^{g/\eps}\eta),\Kop(e^{g'/\eps}\eta)\big)=\frac1\eps\osc(T_\eta g-T_\eta g'),\qquad d_H\big(e^{g/\eps}\eta,e^{g'/\eps}\eta\big)\le\frac1\eps\osc(g-g').
\end{equation}
For nonzero finite positive measures $\alpha,\alpha'$ and $x,x'\in\Td$,
\[
\frac{\Kop\alpha(x)\,\Kop\alpha'(x')}{\Kop\alpha(x')\,\Kop\alpha'(x)}=\frac{\iint k(x,y)\,k(x',y')\dd\alpha(y)\dd\alpha'(y')}{\iint k(x',y)\,k(x,y')\dd\alpha(y)\dd\alpha'(y')}\le\sup_{y,y'}\frac{k(x,y)\,k(x',y')}{k(x',y)\,k(x,y')} ,
\]
and $d_H(\Kop\alpha,\Kop\alpha')$ is the logarithm of the supremum over $x,x'$ of the left-hand side. Hence the projective diameter of $\Kop$ satisfies
\[
\Delta(\Kop)=\sup_{\alpha,\alpha'}d_H(\Kop\alpha,\Kop\alpha')\le\sup_{x,x',y,y'}\frac{\big(c(x',y)-c(x,y)\big)+\big(c(x,y')-c(x',y')\big)}{\eps}\le\frac{2\Dc}\eps .
\]
By the Birkhoff--Hopf theorem~\cite{Birkhoff1957,Bushell1973}, a positive linear map with finite projective diameter $\Delta$ contracts $d_H$ by the factor $\tanh(\Delta/4)$; since $\tanh$ is increasing,
\[
d_H(\Kop\alpha,\Kop\alpha')\le\tanh\big(\Delta(\Kop)/4\big)\,d_H(\alpha,\alpha')\le\tanh\big(\Dc/(2\eps)\big)\,d_H(\alpha,\alpha')=\kappa\,d_H(\alpha,\alpha').
\]
With $\alpha=e^{g/\eps}\eta$, $\alpha'=e^{g'/\eps}\eta$ and~\eqref{eq:A-dH}, this is~\eqref{eq:soft-contraction}.

\emph{Derivatives.} Let $\Phi(x,y)=e^{(g(y)-c(x,y))/\eps}$, so that $Z=Z_{g,\eta}=\int\Phi(\cdot,y)\dd\eta(y)$. Define $P_0=1$ and
\[
P_{\beta+e_i}=\partial_{x_i}P_\beta-\eps^{-1}(\partial_{x_i}c)\,P_\beta\quad(|\beta|\le3),\qquad\text{so that}\qquad\partial^\beta_x\Phi=P_\beta\,\Phi\quad(|\beta|\le4)
\]
by induction. Each $P_\beta$ is a polynomial in $\eps^{-1}$ and in $\partial^{\beta'}_xc$, $|\beta'|\le|\beta|$, so $b_\beta=\sup|P_\beta|$ depends only on $\eps$ and $\|c\|_{C^4}$. Since $|\partial^\beta_x\Phi|\le b_\beta e^{\max g/\eps}$ and these derivatives are jointly continuous, differentiation under the integral sign is justified for $|\beta|\le4$: $Z\in C^4$ and
\[
R_\beta(x):=\frac{\partial^\beta Z(x)}{Z(x)}=\int P_\beta(x,y)\dd\gamma^{g,\eta}_x(y),\qquad|R_\beta|\le b_\beta .
\]
In particular $\partial_iT_\eta g=-\eps R_{e_i}=\int\partial_{x_i}c\dd\gamma^{g,\eta}_x$. Since $\partial_i\log Z=R_{e_i}$ and $\partial_iR_\beta=R_{\beta+e_i}-R_\beta R_{e_i}$, induction gives polynomials $Q_\alpha$ with integer coefficients, depending only on $\alpha$, such that
\[
\begin{gathered}
D^\alpha T_\eta g=-\eps\,Q_\alpha\big((R_\beta)_{0<\beta\le\alpha}\big),\\
\|D^\alpha T_\eta g\|_\infty\le m_\alpha:=\eps\sup\big\{|Q_\alpha(a)|:\ |a_\beta|\le b_\beta\text{ for }0<\beta\le\alpha\big\}
\end{gathered}
\qquad(1\le|\alpha|\le4),
\]
uniformly in $g$ and $\eta$.

\subsection{The self-potential}\label{app:self}

Let $(f,g)$ be potentials for $(\mu,\mu)$. Then $(g,f)$ also solves~\eqref{eq:schrodinger-system}, so $(g,f)=(f+s,g-s)$ for some $s\in\R$ by \cref{prop:potentials}, and $p=f+s/2$ satisfies
\[
T_\mu p=T_\mu f-\tfrac s2=g-\tfrac s2=f+\tfrac s2=p .
\]
If $p$ and $p'$ are two fixed points of $T_\mu$, then $(p,p)$ and $(p',p')$ solve~\eqref{eq:schrodinger-system}, so $(p',p')=(p+s,p-s)$ and $s=0$. Thus $p_\mu$ exists and is unique; it lies in $C^4$ by \cref{lem:soft}, and $\OT(\mu,\mu)=2\int p_\mu\dd\mu$ by~\eqref{eq:weak-duality}. Since $k=e^{-c/\eps}$, the self-equation $p_\mu=T_\mu p_\mu$ reads
\[
\omega_\mu(x)=e^{-p_\mu(x)/\eps}=Z_{p_\mu,\mu}(x)=\int k(x,y)\,e^{p_\mu(y)/\eps}\dd\mu(y)=\Kop\beta_\mu(x).
\]
Then $\omega_\mu\beta_\mu=e^{-p_\mu/\eps}e^{p_\mu/\eps}\mu=\mu$ and $\iint k\dd\beta_\mu\dd\beta_\mu=\int\omega_\mu\dd\beta_\mu=\mu(\Td)=1$, which is~\eqref{eq:transformed}.

\subsection{Proof of \texorpdfstring{\cref{lem:terminal-derivative}}{the terminal-derivative lemma}}\label{app:terminal-proof}

\emph{First variation.} By~\cite[Proposition~2]{FeydyEtAl2019}, $\OT$ is differentiable along linear interpolations of its arguments, with gradient given by the potentials. Along $\mu_t=(1-t)\mu+t\mu'$, the potentials of $(\mu,\nu)$ are $(f_{\mu,\nu},g_{\mu,\nu})$ and those of $(\mu,\mu)$ are $(p_\mu,p_\mu)$, so
\[
\frac{\ds}{\ds t}\OT(\mu_t,\nu)\Big|_{t=0^+}=\int f_{\mu,\nu}\dd(\mu'-\mu),\qquad\frac{\ds}{\ds t}\OT(\mu_t,\mu_t)\Big|_{t=0^+}=2\int p_\mu\dd(\mu'-\mu).
\]
Hence $\frac{\ds}{\ds t}\Sk(\mu_t,\nu)|_{t=0^+}=\int(f_{\mu,\nu}-p_\mu)\dd(\mu'-\mu)$, and the constant in~\eqref{eq:h} does not change the pairing because $(\mu'-\mu)(\Td)=0$. This is~\eqref{eq:first-variation}.

\emph{Uniform bounds.} By~\eqref{eq:soft-Lip} and \cref{lem:soft}, $f_{\mu,\nu}=T_\nu g_{\mu,\nu}$ and $p_\mu=T_\mu p_\mu$ are $\Lc$-Lipschitz with $\|D^\alpha f_{\mu,\nu}\|_\infty,\|D^\alpha p_\mu\|_\infty\le m_\alpha$. Hence $\hnu(\mu)$ is $2\Lc$-Lipschitz and $\|D^\alpha\hnu(\mu)\|_\infty\le2m_\alpha$ for $1\le|\alpha|\le3$. Since $\int\hnu(\mu)\dd x=0$, $\hnu(\mu)$ vanishes somewhere, so
\[
\|\hnu(\mu)\|_\infty\le\osc(\hnu(\mu))\le2\Lc D=2\Dc,\qquad M_h:=2\Dc+2\sum_{1\le|\alpha|\le3}m_\alpha .
\]

\emph{Change of marginal.} Let $h$ be $\Lc$-Lipschitz with $\osc(h)\le\Dc$, fix $x$, and let $\chi(y)=e^{(h(y)-c(x,y))/\eps}$. Then $\osc(h-c(x,\cdot))\le2\Dc$ and $\Lip(h-c(x,\cdot))\le2\Lc$, so $\max\chi/\min\chi\le e^{2\Dc/\eps}$ and $\Lip(\chi)\le\frac{2\Lc}\eps\max\chi$. With $Z=\int\chi\dd\mu$ and $Z'=\int\chi\dd\mu'$, both at least $\min\chi$, the mean value theorem and the Kantorovich--Rubinstein formula give
\begin{equation}\label{eq:marginal-change}
\begin{aligned}
|T_\mu h(x)-T_{\mu'}h(x)|=\eps\,|\log Z-\log Z'|&\le\eps\,\frac{|Z-Z'|}{\min\chi}\le\eps\,\frac{\Lip(\chi)}{\min\chi}\,\Wone(\mu,\mu')\\
&\le2\Lc\,\frac{\max\chi}{\min\chi}\,\Wone(\mu,\mu')\le A_c\Wone(\mu,\mu').
\end{aligned}
\end{equation}

\emph{Oscillations.} Let $(f,g)$ and $(f',g')$ be potentials of $(\mu,\nu)$ and $(\mu',\nu)$, $p=p_\mu$ and $p'=p_{\mu'}$. Since $g=T_\mu T_\nu g$ and $g'=T_{\mu'}T_\nu g'$,
\[
g-g'=\big(T_\mu T_\nu g-T_\mu T_\nu g'\big)+\big(T_\mu h-T_{\mu'}h\big),\qquad h=T_\nu g' .
\]
By~\eqref{eq:soft-contraction} applied twice, the first bracket has oscillation at most $\kappa^2\osc(g-g')$. By~\eqref{eq:soft-Lip}, $h$ satisfies the hypotheses of~\eqref{eq:marginal-change}, so the second bracket has sup norm at most $A_c\Wone(\mu,\mu')$ and oscillation at most $2A_c\Wone(\mu,\mu')$. Since $\osc(g-g')<\infty$ and $\kappa<1$,
\[
\begin{aligned}
\osc(g-g')&\le\frac{2A_c}{1-\kappa^2}\Wone(\mu,\mu'),\\
\osc(f-f')&=\osc(T_\nu g-T_\nu g')\le\kappa\,\osc(g-g')\le\frac{2\kappa A_c}{1-\kappa^2}\Wone(\mu,\mu').
\end{aligned}
\]
Similarly, $p-p'=(T_\mu p-T_\mu p')+(T_\mu p'-T_{\mu'}p')$ and~\eqref{eq:soft-contraction}, \eqref{eq:marginal-change} with $h=p'$ give
\[
\osc(p-p')\le\kappa\,\osc(p-p')+2A_c\Wone(\mu,\mu'),\qquad\text{that is,}\qquad\osc(p-p')\le\frac{2A_c}{1-\kappa}\Wone(\mu,\mu').
\]

\emph{Conclusion.} The function $\hnu(\mu)-\hnu(\mu')$ has zero mean, so its sup norm is at most its oscillation:
\[
\|\hnu(\mu)-\hnu(\mu')\|_\infty\le\osc(f-f')+\osc(p-p')\le L_h\Wone(\mu,\mu'),\qquad L_h:=2A_c\Big(\frac{\kappa}{1-\kappa^2}+\frac1{1-\kappa}\Big).
\]
The constants depend on $c$, $\eps$ and $d$ only, not on $\nu$ or on the gauge of the potentials.

\subsection{Proof of \texorpdfstring{\cref{prop:TKI}}{the transformed-kernel inequality}}\label{app:TKI-proof}

Use $(f,g)=(p_\mu,p_\eta)$ as a competitor in~\eqref{eq:weak-duality} for $(\mu,\eta)$. Since
\[
e^{(p_\mu(x)+p_\eta(y)-c(x,y))/\eps}\dd\mu(x)\dd\eta(y)=k(x,y)\dd\beta_\mu(x)\dd\beta_\eta(y),
\]
we obtain
\[
\OT(\mu,\eta)\ge\int p_\mu\dd\mu+\int p_\eta\dd\eta-\eps\big(\langle\beta_\mu,\beta_\eta\rangle_{\Hsd}-1\big).
\]
By \app{app:self}, $\frac12\OT(\mu,\mu)+\frac12\OT(\eta,\eta)=\int p_\mu\dd\mu+\int p_\eta\dd\eta$. Subtracting, and using $\|\beta_\mu\|_{\Hsd}=\|\beta_\eta\|_{\Hsd}=1$,
\[
\Sk(\mu,\eta)\ge\eps\big(1-\langle\beta_\mu,\beta_\eta\rangle_{\Hsd}\big)=\frac\eps2\Big(\|\beta_\mu\|^2_{\Hsd}+\|\beta_\eta\|^2_{\Hsd}-2\langle\beta_\mu,\beta_\eta\rangle_{\Hsd}\Big)=\frac\eps2\|\beta_\mu-\beta_\eta\|^2_{\Hsd}.
\]
If $\Sk(\mu,\eta)=0$, then $\beta_\mu=\beta_\eta$ because $\|\cdot\|_{\Hsd}$ is a norm under \A{K}; hence $\omega_\mu=\Kop\beta_\mu=\Kop\beta_\eta=\omega_\eta$ and $\mu=\omega_\mu\beta_\mu=\omega_\eta\beta_\eta=\eta$. Finally, if $\mu_n\to\eta$ narrowly, then $\Sk(\mu_n,\eta)\to\Sk(\eta,\eta)=0$ by \cref{lem:OT-Lipschitz}. Conversely, if $\Sk(\mu_n,\eta)\to0$, every narrow cluster point $\mu$ of $(\mu_n)$ satisfies $\Sk(\mu,\eta)=0$ by the same continuity, so $\mu=\eta$; since $\PT$ is compact, $\mu_n\to\eta$. This is the metrization statement of~\cite[Theorem~1]{FeydyEtAl2019}.

\section{Parabolic equations}\label{app:pde}

Functions on $\Td$ are identified with $\Z^d$-periodic functions on $\R^d$, and parabolic H\"older spaces on $[0,T]\times\Td$ with those of periodic functions. We use two facts on $[0,T]\times\R^d$ for $\mathcal L=\partial_t-a\Delta-\mathbf b\cdot\nabla-c_0$ with $\mathbf b,c_0$ bounded and H\"older continuous.
\begin{enumerate}[label=\textup{(P\arabic*)},leftmargin=*]
\item\label{P1} \emph{Fundamental solution}~\cite[Ch.~1]{Friedman1964}. $\mathcal L$ has a fundamental solution $\Gamma(t,x;s,y)$ with a Gaussian upper bound. For bounded continuous $\psi$, $u(t,x)=\int\Gamma(t,x;0,y)\psi(y)\dd y$ belongs to $C^{1,2}((0,T]\times\R^d)\cap C([0,T]\times\R^d)$ and solves $\mathcal Lu=0$, $u(0)=\psi$. In the parametrix construction, $\Gamma=Z+\int\!\!\int Z\,\Phi$, where $Z$ is the Gaussian kernel of $\partial_t-a\Delta$ and $\Phi$ is the sum of the Neumann series of a Volterra equation with kernel $\mathcal LZ=-(\mathbf b\cdot\nabla_x+c_0)Z$. Since $Z$ depends on $x-y$ only, every term of the series is invariant under $(x,y)\mapsto(x+k,y+k)$, $k\in\Z^d$, when $\mathbf b$ and $c_0$ are periodic. Hence $\Gamma(t,x+k;s,y+k)=\Gamma(t,x;s,y)$, and for periodic $\psi$,
\[
u(t,x+k)=\int\Gamma(t,x+k;0,y)\,\psi(y)\dd y=\int\Gamma(t,x;0,y')\,\psi(y'+k)\dd y'=u(t,x).
\]
\item\label{P2} \emph{Strong maximum principle}~\cite[Ch.~2]{Friedman1964}. If $u\in C^{1,2}((0,T]\times\R^d)$ satisfies $a\Delta u+\mathbf b\cdot\nabla u+c_0u-\partial_tu\ge0$ with $c_0\le0$ and attains a nonnegative maximum at $(t_0,x_0)$ with $t_0>0$, then $u$ is constant on $(0,t_0]\times\R^d$.
\end{enumerate}

\subsection{Proof of \texorpdfstring{\cref{lem:FP-unique}}{the uniqueness lemma}}\label{app:test}

Let $\rho,\rho'$ be two such curves, $t\in(0,T]$ and $f\in C^\infty(\Td)$. By~\ref{P1} with $\mathbf b(\tau,x)=b(t-\tau,x)$, $c_0=0$ and $\psi=f$, applied after the time reversal $s=t-\tau$, there is a periodic $g\in C^{1,2}([0,t)\times\Td)\cap C([0,t]\times\Td)$ with
\[
\partial_sg+a\Delta g+b\cdot\nabla g=0\quad\text{on }[0,t)\times\Td,\qquad g(t)=f .
\]
For $\delta\in(0,t)$, $g\in C^{1,2}([0,t-\delta]\times\Td)$ is a test function in~\eqref{eq:weakFP} at time $t-\delta$, with $u=b$, so
\[
\int g(t-\delta)\dd\rho_{t-\delta}-\int g(0)\dd\rho_0=\int_0^{t-\delta}\!\!\int\big(\partial_sg+a\Delta g+b\cdot\nabla g\big)\dd\rho_s\dd s=0 .
\]
Since $g$ is uniformly continuous on $[0,t]\times\Td$ and $\rho_{t-\delta}\to\rho_t$ narrowly,
\[
\Big|\int g(t-\delta)\dd\rho_{t-\delta}-\int f\dd\rho_t\Big|\le\|g(t-\delta)-f\|_\infty+\Big|\int f\dd(\rho_{t-\delta}-\rho_t)\Big|\xrightarrow[\delta\downarrow0]{}0 .
\]
The same holds for $\rho'$. Hence $\int f\dd\rho_t=\int g(0)\dd\rho_0=\int f\dd\rho'_t$ for all $f\in C^\infty(\Td)$, and $\rho_t=\rho'_t$.

\subsection{The frozen equation}\label{app:frozen}

We complete the proof of \cref{lem:frozen}. Fix $\gamma\in(0,1)$.

\emph{Data.} By~\eqref{eq:conv-Lip} and the modulus of $r$,
\[
|F_r(t,x)-F_r(s,y)|\le|W*r_t(x)-W*r_t(y)|+\|W*r_t-W*r_s\|_\infty\le\|\nabla W\|_\infty\big(d(x,y)+K_0|t-s|^{1/2}\big),
\]
so, since the parabolic distance is at most $D+T^{1/2}$,
\begin{equation}\label{eq:B-Fr-Holder}
\|F_r\|_{C^{\gamma/2,\gamma}}\le H_\gamma:=\|W\|_\infty+\|\nabla W\|_\infty\max\{1,K_0\}\big(D+T^{1/2}\big)^{1-\gamma},
\end{equation}
independently of $r$. The terminal datum $\psi_r=e^{-G_r/(2a)}$ satisfies $\|\psi_r\|_{C^3}\le N_0(\Mgen,a)$ by the chain rule.

\emph{Existence and Schauder bounds.} With $v(\tau)=w(T-\tau)$ and $V(\tau)=F_r(T-\tau)/(2a)$, \eqref{eq:frozen-linear} becomes $\partial_\tau v=a\Delta v-Vv$, $v(0)=\psi_r$. Writing $v=\psi_r+z$, the function $z$ must solve
\[
\partial_\tau z=a\Delta z-Vz+f_r,\qquad z(0)=0,\qquad f_r:=a\Delta\psi_r-V\psi_r .
\]
Since $C^{\gamma/2,\gamma}$ is a Banach algebra and $\Delta\psi_r$ is time independent and $\|\psi_r\|_{C^3}$-Lipschitz, $\|V\|_{C^{\gamma/2,\gamma}}+\|f_r\|_{C^{\gamma/2,\gamma}}$ is bounded in terms of $a$, $D$, $H_\gamma$ and $N_0$. The whole-space parabolic Schauder theory~\cite[Ch.~8]{Krylov1996} applies to the Cauchy problem with zero initial datum and coefficient and source in $C^{\gamma/2,\gamma}([0,T]\times\R^d)$: there is a unique solution $z\in C^{1+\gamma/2,2+\gamma}([0,T]\times\R^d)$, and its norm is bounded by a constant times $\|f_r\|_{C^{\gamma/2,\gamma}}$, the constant depending on $d,\gamma,a,T$ and $\|V\|_{C^{\gamma/2,\gamma}}$. The translate $z(\cdot,\cdot+k)$, $k\in\Z^d$, solves the same problem, so $z$ is periodic by uniqueness. Hence $w_r=\psi_r+z(T-\cdot)$ solves~\eqref{eq:frozen-linear}, and
\[
\|w_r\|_{C^{1+\gamma/2,2+\gamma}}\le N_1=N_1\big(d,\gamma,a,T,\|W\|_{C^1},K_0,\Mgen\big).
\]

\emph{Feynman--Kac formula and uniqueness.} Let $w\in C^{1,2}([0,T)\times\Td)\cap C([0,T]\times\Td)$ solve~\eqref{eq:frozen-linear}, fix $(t,x)$, and let
\[
Y_s=x+\sigma B_s\ \text{modulo }\Z^d,\qquad\mathcal E_s=\exp\Big(-\frac1{2a}\int_0^sF_r(t+\theta,Y_\theta)\dd\theta\Big),\qquad M_s=w(t+s,Y_s)\,\mathcal E_s .
\]
On $[0,T-t-\delta]$, It\^o's formula~\cite[Section~3.3]{KaratzasShreve1991}, the product rule and~\eqref{eq:frozen-linear} give
\[
\ds M_s=\mathcal E_s\Big(\partial_tw+a\Delta w-\frac{F_r}{2a}w\Big)(t+s,Y_s)\dd s+\sigma\mathcal E_s\nabla w(t+s,Y_s)\cdot\dd B_s=\sigma\mathcal E_s\nabla w(t+s,Y_s)\cdot\dd B_s ,
\]
with a bounded integrand, so $\Ex M_{T-t-\delta}=M_0=w(t,x)$. Since $w$ is bounded and continuous on $[0,T]\times\Td$ and $\mathcal E_s\le e^{T\|W\|_\infty/(2a)}$, dominated convergence as $\delta\downarrow0$ gives
\begin{equation}\label{eq:FK-derivation}
w(t,x)=\Ex M_{T-t}=\Ex\Big[w(T,Y_{T-t})\,\mathcal E_{T-t}\Big]=\Ex\big[\exp I_r(t,x)\big],
\end{equation}
which is~\eqref{eq:FK-rep}. The right-hand side depends only on the data, so~\eqref{eq:frozen-linear} has at most one solution in this class, and the Schauder solution is $w_r$.

\emph{Positivity and transfer.} Since $|I_r|\le m:=(\Mgen+T\|W\|_\infty)/(2a)$ pathwise, \eqref{eq:FK-rep} gives $e^{-m}\le w_r\le e^m$. The derivatives of $\phi_r=-2a\log w_r$ entering the norm of $C^{1+\gamma/2,2+\gamma}$ are polynomials in $w_r^{-1}$ and the corresponding derivatives of $w_r$, and $|w_r^{-1}(p)-w_r^{-1}(q)|\le e^{2m}|w_r(p)-w_r(q)|$. Hence $\|\phi_r\|_{C^{1+\gamma/2,2+\gamma}}$ is bounded in terms of $a$, $m$ and $N_1$, independently of $r$.

\subsection{Completion of the proof of \texorpdfstring{\cref{thm:existence}}{the existence theorem}}\label{app:existence}

We use the notation of \cref{sec:existence}, with a general terminal map and $B=\Lgen+T\|\nabla W\|_\infty$.

\emph{Ambient Banach space.} Let $\mathcal M_{BL}$ be the completion of the space of finite signed measures for the norm $\|\vartheta\|_{BL}=\sup\{\int f\dd\vartheta:\|f\|_\infty+\Lip(f)\le1\}$. For $\mu,\eta\in\PT$,
\begin{equation}\label{eq:B-BL}
\|\mu-\eta\|_{BL}\le\Wone(\mu,\eta)\le\big(1+\tfrac D2\big)\|\mu-\eta\|_{BL}.
\end{equation}
The first inequality holds because admissible $f$ are $1$-Lipschitz. For the second, if $\Lip(f)\le1$ and $s=\frac12(\max f+\min f)$, then $\|f-s\|_\infty\le D/2$, so $(f-s)/(1+D/2)$ is admissible in $\|\cdot\|_{BL}$ and
\[
\int f\dd(\mu-\eta)=\int(f-s)\dd(\mu-\eta)\le\big(1+\tfrac D2\big)\|\mu-\eta\|_{BL}.
\]
Thus $\mathcal C\subset C([0,T];\mathcal M_{BL})$, a Banach space for $\sup_t\|\cdot\|_{BL}$; on $\mathcal C$ this norm is equivalent to the uniform $\Wone$ distance, and convex combinations in the vector space are the mixtures of \cref{sec:existence}. By Step~1 of that proof, $\mathcal C$ is a nonempty, convex, compact subset of a Banach space.

\emph{Continuity of $\Phi$.} Let $r_n\to r$ in $\mathcal C$, and let $m$ and $N_1$ be the constants of \app{app:frozen}.
\begin{enumerate}[label=(\alph*),leftmargin=*]
\item \emph{Data.} By~\eqref{eq:conv-Lip} and the continuity of the terminal map,
\[
\|F_{r_n}-F_r\|_\infty\le\|\nabla W\|_\infty\sup_t\Wone(r_{n,t},r_t)\to0,\qquad\|w_{r_n}(T)-w_r(T)\|_\infty\le\frac{e^m}{2a}\|G_{r_n}-G_r\|_\infty\to0 .
\]
\item \emph{Compactness.} By \cref{lem:frozen}, $\sup_n\|w_{r_n}\|_{C^{1+\gamma/2,2+\gamma}}\le N_1$, so $w_{r_n}$, $\partial_tw_{r_n}$, $\nabla w_{r_n}$ and $D^2w_{r_n}$ are uniformly bounded and equicontinuous on the compact set $[0,T]\times\Td$. By the Arzel\`a--Ascoli theorem every subsequence has a further subsequence converging in $C^{1,2}([0,T]\times\Td)$; by \textup{(a)}, the limit is a classical solution of~\eqref{eq:frozen-linear} for $r$, hence equals $w_r$ by uniqueness. Thus the whole sequence satisfies $w_{r_n}\to w_r$ in $C^{1,2}$.
\item \emph{Gradients.} Since $\nabla\phi_r=-2a\nabla w_r/w_r$ and $w_{r_n},w_r\ge e^{-m}$,
\[
\|\nabla\phi_{r_n}-\nabla\phi_r\|_\infty\le2a\big(e^m\|\nabla w_{r_n}-\nabla w_r\|_\infty+e^{2m}\|\nabla w_r\|_\infty\|w_{r_n}-w_r\|_\infty\big)\to0 .
\]
\end{enumerate}
By \cref{lem:frozen}, $\Lambda_2:=\sup_{r\in\mathcal C}\|D^2\phi_r\|_\infty<\infty$, so the lifted drifts $-\nabla\phi_r$ are $\Lambda_2$-Lipschitz in space. Let $\tilde X^n$ and $\tilde X$ solve the lifted equations for $r_n$ and $r$ with the same initial variable and the same Brownian motion. The noise cancels in the difference, and
\[
\begin{aligned}
|\tilde X^n_t-\tilde X_t|&\le\int_0^t\big|\nabla\phi_{r_n}(s,\tilde X^n_s)-\nabla\phi_r(s,\tilde X^n_s)\big|\dd s+\int_0^t\big|\nabla\phi_r(s,\tilde X^n_s)-\nabla\phi_r(s,\tilde X_s)\big|\dd s\\
&\le t\,\|\nabla\phi_{r_n}-\nabla\phi_r\|_\infty+\Lambda_2\int_0^t|\tilde X^n_s-\tilde X_s|\dd s .
\end{aligned}
\]
Gronwall's inequality gives $|\tilde X^n_t-\tilde X_t|\le Te^{\Lambda_2T}\|\nabla\phi_{r_n}-\nabla\phi_r\|_\infty$ pathwise. Coupling $\Phi(r_n)_t$ and $\Phi(r)_t$ through the projections of $(\tilde X^n_t,\tilde X_t)$ onto $\Td$,
\[
\sup_{t\in[0,T]}\Wone\big(\Phi(r_n)_t,\Phi(r)_t\big)\le\sup_{t\in[0,T]}\Ex|\tilde X^n_t-\tilde X_t|\le Te^{\Lambda_2T}\|\nabla\phi_{r_n}-\nabla\phi_r\|_\infty\to0 .
\]
By~\eqref{eq:B-BL}, $\Phi$ is continuous for the norm of $C([0,T];\mathcal M_{BL})$.

\emph{The density.} Since $\phi_C\in C^{1+\gamma/2,2+\gamma}$, the coefficients $\mathbf b=\nabla\phi_C$ and $c_0=\Delta\phi_C$ are bounded, H\"older continuous and periodic, and the FP equation $\partial_t\varrho=a\Delta\varrho+\dvg(\varrho\nabla\phi_C)$ reads $\mathcal L\varrho=0$. By~\ref{P1}, $\tilde\varrho(t,x)=\int\Gamma(t,x;0,y)\rho_0(y)\dd y$ is periodic, belongs to $C^{1,2}((0,T]\times\Td)\cap C([0,T]\times\Td)$, and solves $\mathcal L\tilde\varrho=0$, $\tilde\varrho(0)=\rho_0$.

\emph{Nonnegativity.} Let $\lambda_0>\|\Delta\phi_C\|_\infty$ and $\tilde v=e^{-\lambda_0t}\tilde\varrho$, so that
\begin{equation}\label{eq:B-shifted}
\partial_t\tilde v-a\Delta\tilde v-\nabla\phi_C\cdot\nabla\tilde v+(\lambda_0-\Delta\phi_C)\tilde v=0\quad\text{on }(0,T]\times\Td .
\end{equation}
If $\tilde v$ had a negative minimum on $[0,T]\times\Td$, it would be attained at some $(t_0,x_0)$ with $t_0>0$, since $\tilde v(0)=\rho_0\ge0$; there $\partial_t\tilde v\le0$, $\nabla\tilde v=0$, $\Delta\tilde v\ge0$ and $(\lambda_0-\Delta\phi_C)\tilde v<0$, so the left-hand side of~\eqref{eq:B-shifted} would be negative. Hence $\tilde\varrho\ge0$.

\emph{Identification.} Differentiating under the integral and integrating by parts on $\Td$, for $\zeta\in C^{1,2}([0,t]\times\Td)$ and $s\in(0,t]$,
\[
\frac{\ds}{\ds s}\int\zeta\tilde\varrho\dd x=\int\big(\partial_s\zeta\,\tilde\varrho+\zeta\,(a\Delta\tilde\varrho+\dvg(\tilde\varrho\nabla\phi_C))\big)\dd x=\int\big(\partial_s\zeta+a\Delta\zeta-\nabla\phi_C\cdot\nabla\zeta\big)\tilde\varrho\dd x .
\]
With $\zeta=1$ and the continuity of $\tilde\varrho$ at $t=0$, $\int\tilde\varrho(t)\dd x=\int\rho_0\dd x=1$. Integrating over $[\delta,t]$ and letting $\delta\downarrow0$, using the uniform continuity of $\tilde\varrho$ and $\zeta$ on $[0,t]\times\Td$, shows that $t\mapsto\tilde\varrho(t)\dd x$ is a narrowly continuous curve of probability measures satisfying~\eqref{eq:weakFP} with $u=-\nabla\phi_C\in C^{\gamma/2,\gamma}$. By \cref{lem:FP-unique}, $\rho_{C,t}=\tilde\varrho(t)\dd x$.

\emph{Positivity.} The function $u=-\tilde v\le0$ satisfies $a\Delta u+\nabla\phi_C\cdot\nabla u+(\Delta\phi_C-\lambda_0)u-\partial_tu=0$ with $\Delta\phi_C-\lambda_0\le0$. If $\tilde\varrho(t_0,x_0)=0$ with $t_0>0$, then $u$ attains its maximum $0$ at $(t_0,x_0)$, and~\ref{P2} gives $\tilde\varrho\equiv0$ on $(0,t_0]\times\Td$, contradicting $\int\tilde\varrho(t)\dd x=1$. Hence $\tilde\varrho>0$ on $(0,T]\times\Td$, and $\min_{[\delta,T]\times\Td}\tilde\varrho>0$ by compactness. This proves \textup{(iv)}. The argument uses only $\phi_C\in C^{1+\gamma/2,2+\gamma}$ and~\eqref{eq:weakFP} with $u=-\nabla\phi_C$, so it applies to any $(\bar\phi,\bar\rho)$ with $\bar\phi\in C^{1+\gamma/2,2+\gamma}$ and $(\bar\rho,-\nabla\bar\phi)\in\Adm$.

\section{Law--flux compactness and the entropy bound}\label{app:fluxes}

\subsection{Proof of \texorpdfstring{\cref{prop:compactness}}{the compactness proposition}}\label{app:compactness}

\emph{Step 1: equicontinuity.} Let $0\le r<t\le T$ and let $f$ be $1$-Lipschitz. For $s>0$ let $g_s$ be the density of $Y\sim\mathcal N(0,2sI_d)$ and $f_s=\Theta_s*f=\Ex f(\cdot-Y)$, with positions modulo $\Z^d$. Then $f_s$ is smooth, $|\nabla f_s|\le1$, and, writing $\partial_if_s=(\partial_if)*g_s$ and using $\nabla g_s(y)=-\frac y{2s}g_s(y)$,
\[
\|f-f_s\|_\infty\le\Ex|Y|\le\sqrt{2sd},\qquad\|\Delta f_s\|_\infty\le\int|\nabla g_s|\dd y=\frac{\Ex|Y|}{2s}\le\sqrt{\frac d{2s}} .
\]
Testing~\eqref{eq:weakFP} with the time-independent function $\zeta=f_s$ at times $t$ and $r$ and subtracting,
\[
\int f_s\dd(\rho_{n,t}-\rho_{n,r})=\int_r^t\!\!\int\big(a\Delta f_s+u_n\cdot\nabla f_s\big)\dd\rho_{n,\theta}\dd\theta ,
\]
and the Cauchy--Schwarz inequality gives $\int_r^t\!\int|u_n|\dd\rho_{n,\theta}\dd\theta\le\sqrt{2K_0}\,(t-r)^{1/2}$. Therefore
\[
\Big|\int f\dd(\rho_{n,t}-\rho_{n,r})\Big|\le2\|f-f_s\|_\infty+\Big|\int f_s\dd(\rho_{n,t}-\rho_{n,r})\Big|\le2\sqrt{2sd}+a\sqrt{\frac d{2s}}\,(t-r)+\sqrt{2K_0}\,(t-r)^{1/2}.
\]
The choice $s=(t-r)/2$ gives the bound $(2\sqrt d+a\sqrt d+\sqrt{2K_0})(t-r)^{1/2}=K_1(t-r)^{1/2}$, and the supremum over $f$ gives~\eqref{eq:W1-holder}. By the Arzel\`a--Ascoli theorem for equicontinuous curves in the compact metric space $(\PT,\Wone)$, a subsequence converges uniformly to some $\rho\in C([0,T];\PT)$ with $\rho(0)=\rho_0$.

\emph{Step 2: fluxes.} Let $\varrho_n=\rho_{n,t}\otimes\dd t$ and $m_n=u_n\varrho_n$. For every interval $I\subset[0,T]$, by the Cauchy--Schwarz inequality,
\begin{equation}\label{eq:flux-interval}
|m_n|(I\times\Td)=\int_I\!\int|u_n|\dd\rho_{n,t}\dd t\le\sqrt{2K_0|I|}.
\end{equation}
The measures $m_n$ are thus bounded in the dual of the separable Banach space $C([0,T]\times\Td;\R^d)$, and by the sequential Banach--Alaoglu theorem a further subsequence converges narrowly to a finite vector measure $m$. For continuous $\zeta$, $\int\zeta\dd\varrho_n=\int_0^T\!\int\zeta(t,\cdot)\dd\rho_{n,t}\dd t\to\int\zeta\dd\varrho$ by dominated convergence in $t$, where $\varrho=\rho_t\otimes\dd t$; thus $\varrho_n\to\varrho$ narrowly. \Cref{lem:weighted-flux} below gives $m=u\varrho$ with $u\in L^2(\varrho)$, and~\eqref{eq:flux-lsc} is~\eqref{eq:K-lsc}.

\begin{lemma}\label{lem:weighted-flux}
Let $\varrho$ be a finite nonnegative measure and $m$ a finite $\R^d$-valued measure on $[0,T]\times\Td$, and suppose that the supremum $K_*$ in~\eqref{eq:kinetic-dual} is finite. Then $m=u\varrho$ with $u\in L^2(\varrho;\R^d)$ and $\frac12\int|u|^2\dd\varrho\le K_*$. If $\varrho_n\to\varrho$ and $m_n\to m$ narrowly, with $m_n=u_n\varrho_n$ and $\sup_n\frac12\int|u_n|^2\dd\varrho_n<\infty$, then $m=u\varrho$ and
\begin{equation}\label{eq:flux-lsc}
\frac12\int|u|^2\dd\varrho\le\liminf_{n\to\infty}\frac12\int|u_n|^2\dd\varrho_n .
\end{equation}
\end{lemma}

\begin{proof}
For continuous $\Psi$ and $s\in\R$, the definition of $K_*$ applied to $s\Psi$ gives
\[
s\int\Psi\cdot\dd m-\frac{s^2}2\int|\Psi|^2\dd\varrho\le K_*\qquad\text{for all }s\in\R .
\]
If $\int|\Psi|^2\dd\varrho=0$, letting $s\to\pm\infty$ gives $\int\Psi\cdot\dd m=0$; otherwise the choice $s=\int\Psi\cdot\dd m/\int|\Psi|^2\dd\varrho$ gives
\[
\Big|\int\Psi\cdot\dd m\Big|\le\sqrt{2K_*}\,\|\Psi\|_{L^2(\varrho)} .
\]
Thus $\Psi\mapsto\int\Psi\cdot\dd m$ extends from the dense set of continuous fields to a bounded functional on $L^2(\varrho;\R^d)$, which by the Riesz representation theorem is $\Psi\mapsto\int\Psi\cdot u\dd\varrho$ with $\|u\|_{L^2(\varrho)}\le\sqrt{2K_*}$. Two finite vector measures that agree on continuous fields coincide, so $m=u\varrho$. For the second part, completing the square as in \cref{sec:admissible},
\[
\int\Psi\cdot\dd m_n-\frac12\int|\Psi|^2\dd\varrho_n\le\frac12\int|u_n|^2\dd\varrho_n\qquad\text{for each continuous }\Psi .
\]
Passing to the limit along a subsequence realizing the $\liminf$, and then taking the supremum over $\Psi$, gives $K_*\le\liminf_n\frac12\int|u_n|^2\dd\varrho_n<\infty$, and the first part applies.
\end{proof}

\emph{Step 3: passage to the limit at every time.} Fix $t\in(0,T]$ and $\zeta\in C^{1,2}([0,t]\times\Td)$, and write~\eqref{eq:weakFP} for $(\rho_n,u_n)$ as
\[
\int\zeta(t)\dd\rho_{n,t}-\int\zeta(0)\dd\rho_0=\int_0^t\!\!\int\big(\partial_s\zeta+a\Delta\zeta\big)\dd\rho_{n,s}\dd s+\int\mathbf 1_{[0,t]}(s)\,\nabla\zeta\cdot\dd m_n .
\]
The terms involving $\rho_n$ converge by uniform $\Wone$ convergence and dominated convergence in $s$. The indicator is discontinuous, so the narrow convergence of $m_n$ does not apply directly. For $\delta\in(0,t)$ let $\chi_\delta(s)=\min\{1,(t-s)_+/\delta\}$; then $\chi_\delta\nabla\zeta$, extended by zero to $(t,T]$, is continuous, and $0\le\mathbf 1_{[0,t]}-\chi_\delta\le\mathbf 1_{[t-\delta,t]}$. By~\eqref{eq:flux-interval} for $m_n$, and by the same bound for $m=u\varrho$, which follows from the Cauchy--Schwarz inequality and~\eqref{eq:flux-lsc},
\[
\Big|\int(\mathbf 1_{[0,t]}-\chi_\delta)\nabla\zeta\cdot\dd m_n\Big|+\Big|\int(\mathbf 1_{[0,t]}-\chi_\delta)\nabla\zeta\cdot\dd m\Big|\le2\|\nabla\zeta\|_\infty\sqrt{2K_0\delta}\qquad\text{for all }n,
\]
while $\int\chi_\delta\nabla\zeta\cdot\dd m_n\to\int\chi_\delta\nabla\zeta\cdot\dd m$ as $n\to\infty$ for fixed $\delta$. Hence
\[
\limsup_{n\to\infty}\Big|\int\mathbf 1_{[0,t]}\nabla\zeta\cdot\dd m_n-\int\mathbf 1_{[0,t]}\nabla\zeta\cdot\dd m\Big|\le2\|\nabla\zeta\|_\infty\sqrt{2K_0\delta}\xrightarrow[\delta\downarrow0]{}0 ,
\]
and the flux terms converge to $\int_0^t\!\int u\cdot\nabla\zeta\dd\rho_s\dd s$. Thus $(\rho,u)$ satisfies~\eqref{eq:weakFP}, $(\rho,u)\in\Adm$, and the subsequence converges to $(\rho,u\varrho)$ in $\tau$. This completes the proof of \cref{prop:compactness}.

\begin{remark}\label{rem:metrizable}
The topology $\tau$ is metrizable on each uniformly action-bounded set $\{(\rho,u\varrho):(\rho,u)\in\Adm,\ \Kin(\rho,u)\le K_0\}$, for instance by
\[
\sup_{t\in[0,T]}\Wone(\rho_t,\rho'_t)+\sum_{j\ge1}2^{-j}\Big|\int\Psi_j\cdot\dd(m-m')\Big|,
\]
with $(\Psi_j)$ dense in the unit ball of $C([0,T]\times\Td;\R^d)$: on such a set the total variations of the fluxes are at most $\sqrt{2K_0T}$ by~\eqref{eq:flux-interval}, and on bounded sets the series metrizes convergence against continuous fields. By~\eqref{eq:K-by-J}, the sequences occurring in \cref{thm:gamma} lie in such sets, on which sequential $\Gamma$-convergence is $\Gamma$-convergence for a metric~\cite{DalMaso1993}.
\end{remark}

\subsection{Proof of \texorpdfstring{\cref{prop:entropy}}{the entropy proposition}}\label{app:entropy}

Fix $t\in(0,T]$ and $f\in C^\infty(\Td)$, and let $w(s)=\Theta_{a(t-s)}*e^f$ and $\psi=\log w$ on $[0,t]\times\Td$. Since $e^f$ is smooth, $w$ is smooth on $[0,t]\times\Td$, solves $\partial_sw+a\Delta w=0$ with $w(t)=e^f$, and takes values in $[\min e^f,\max e^f]$ because $\Theta_{a(t-s)}\ge0$ has unit mass. From $\nabla\psi=\nabla w/w$ and $\Delta\psi=\Delta w/w-|\nabla\psi|^2$,
\begin{equation}\label{eq:log-heat}
\partial_s\psi+a\Delta\psi=\frac{\partial_sw+a\Delta w}{w}-a|\nabla\psi|^2=-a|\nabla\psi|^2,\qquad\psi(t)=f .
\end{equation}
Testing~\eqref{eq:weakFP} at time $t$ with $\zeta=\psi$, and using $u\cdot v-a|v|^2=\frac{|u|^2}{4a}-a\big|v-\frac u{2a}\big|^2\le\frac{|u|^2}{4a}$ with $v=\nabla\psi$,
\[
\int f\dd\rho_t-\int\psi(0)\dd\rho_0=\int_0^t\!\!\int\big(u\cdot\nabla\psi-a|\nabla\psi|^2\big)\dd\rho_s\dd s\le\frac1{4a}\int_0^t\!\!\int|u|^2\dd\rho_s\dd s .
\]
By Jensen's inequality for the concave function $\log$, Fubini's theorem and the evenness of $\Theta_{at}$,
\[
\int\psi(0)\dd\rho_0=\int\log\big(\Theta_{at}*e^f\big)\dd\rho_0\le\log\iint\Theta_{at}(x-y)\,e^{f(y)}\dd y\,\rho_0(x)\dd x=\log\int e^f\dd\eta_t .
\]
With $4a=2\sigma^2$, the last two displays give
\begin{equation}\label{eq:DV-test}
\int f\dd\rho_t-\log\int e^f\dd\eta_t\le\frac1{2\sigma^2}\int_0^t\!\!\int|u|^2\dd\rho_s\dd s\qquad\text{for every }f\in C^\infty(\Td).
\end{equation}
By the Donsker--Varadhan formula~\cite[Section~6.2]{DemboZeitouni1998},
\[
\KL(\mu\,|\,\eta)=\sup\Big\{\int f\dd\mu-\log\int e^f\dd\eta:\ f\in C(\Td)\Big\} ,
\]
and the functional in braces is $2$-Lipschitz in $f$ for the uniform norm, so the supremum may be taken over the dense set $C^\infty(\Td)$. Hence~\eqref{eq:DV-test} gives the first inequality in~\eqref{eq:entropy-bound}; the second holds because $\frac1{2\sigma^2}\int_0^t\!\int|u|^2\dd\rho_s\dd s\le\frac1{\sigma^2}\Kin(\rho,u)$. Under \A{F}, \eqref{eq:entropy-bound} at $t=T$ gives $\KL(\nu\,|\,\eta_T)<\infty$, so $\nu\ll\eta_T\ll\dd x$, since $\eta_T$ has the continuous density $\Theta_{aT}*\rho_0$. If $\nu$ is not absolutely continuous, \A{F} therefore fails, and $V_\infty=+\infty$ by its equivalent form.
\section*{Statements and Declarations}

\subsection*{Funding}

This work was supported by Mohammed VI
Polytechnic University (UM6P).

\subsection*{Competing interests}

The authors declare no competing interests.

\subsection*{Data availability}

No datasets were generated or analysed
during the current study.

\bibliographystyle{amsplain}
\bibliography{refsA}

\end{document}